%% file: main.tex
\documentclass[10pt,twocolumn,letterpaper]{article}

\usepackage{subcaption}
\usepackage{float}
\usepackage{multirow}
\usepackage{makecell}
\usepackage{graphicx}
\usepackage{booktabs}
\usepackage[table]{xcolor}
\usepackage{tabularx}
\usepackage{booktabs}
\usepackage{fvextra}
\definecolor{BestColor}{HTML}{EC7C88}
\definecolor{SecondColor}{HTML}{F6BEC4}
\newcommand{\best}[1]{\cellcolor{BestColor}\textbf{#1}}
\newcommand{\second}[1]{\cellcolor{SecondColor}#1}

\usepackage[pagenumbers]{cvpr} 

\input{preamble}
\definecolor{cvprblue}{rgb}{0.21,0.49,0.74}
\usepackage[pagebackref,breaklinks,colorlinks,allcolors=cvprblue]
{hyperref}

\def\confName{CVPR}
\def\confYear{2027}

\title{Reading Space, Learning Regions: Grounding and Policy Optimization for Medical Reasoning Segmentation}

\author{
Yuming Chen$^{1,2}$,
Tao Zhou$^{3}$,
Yawen Huang$^{4}$,
Yi Zhou$^{1,2}$\thanks{Corresponding author: yizhou.szcn@gmail.com}
\\
$^{1}$School of Computer Science and Engineering, Southeast University, China
\\
$^{2}$Key Laboratory of New Generation Artificial Intelligence Technology
and Its Interdisciplinary
\\
Applications, Ministry of Education, China
\\
$^{3}$School of Computer Science and Engineering,
Nanjing University of Science and Technology, China
\\
$^{4}$Jarvis Research Center, Tencent YouTu Lab, Shenzhen, China
}

\begin{document}
\maketitle
\input{sec/0_abstract}    
\input{sec/1_introduction}
\input{sec/2_related_work}
\input{sec/3_affirmseg}
\input{sec/4_experiments}
\input{sec/5_conclusion}
\input{sec/llm}
{
    \small
    \bibliographystyle{ieeenat_fullname}
    \bibliography{main}
}

\input{sec/X_suppl}

\end{document}

%% file: sec/0_abstract.tex
\begin{abstract}
Medical reasoning segmentation requires interpreting clinical queries and delineating corresponding image regions. Our analyses reveal limited linear decodability of spatial attributes from segmentation-token representations and show that continuous losses can decrease without changing discrete spatial decisions. We propose AFFIRM-Seg, combining affinity-guided grounding with Counterfactual Spatial Policy Optimization (CSPO). AffiConn aligns contextual answer and segmentation-token representations with image features through learned affinities, producing sparse semantic and dense spatial prompts with coarse-mask supervision. CSPO models mask generation as a conditional Bernoulli policy and compares foreground and background Hard Dice rewards at each location while holding other sampled actions fixed. These counterfactual differences guide location-specific updates to AffiConn and the segmentation decoder, complementing group-relative language-policy optimization without additional segmentation-network evaluations. We further introduce ComLesion++-24K, comprising 24,017 samples from 26 public datasets with expanded coverage of challenging lesions and anatomical structures. AFFIRM-Seg achieves 47.17\% Dice on ComLesion++-24K and 51.46\% on U-MRG-14K, surpassing the strongest competing baseline on each dataset by 7.36 and 1.29 percentage points, respectively. Ablations support the complementary contributions of spatial grounding and policy optimization.
\end{abstract}

%% file: sec/1_introduction.tex
\section{Introduction}
\label{sec:introduction}

\begin{figure}[h]
    \centering
    \begin{subfigure}[b]{0.49\linewidth}
        \centering
        \includegraphics[width=\linewidth]{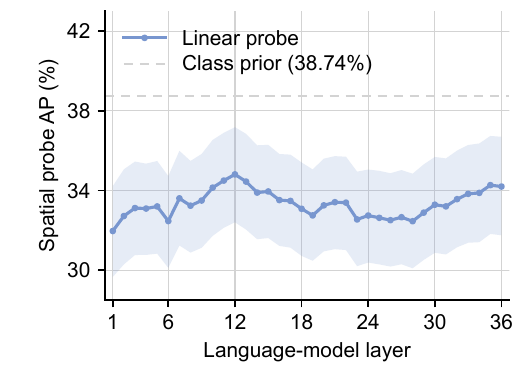}
        \caption{Layerwise spatial decoding}
        \label{fig:intro_rq_spatial}
    \end{subfigure}\hfill
    \begin{subfigure}[b]{0.49\linewidth}
        \centering
        \includegraphics[width=\linewidth]{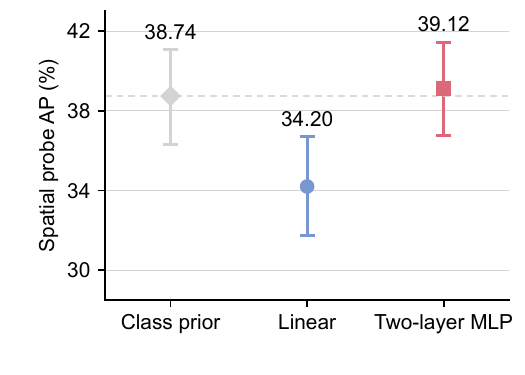}
        \caption{Probe capacity}
        \label{fig:intro_rq_capacity}
    \end{subfigure}

    \medskip
    \begin{subfigure}[b]{0.49\linewidth}
        \centering
        \includegraphics[width=\linewidth]{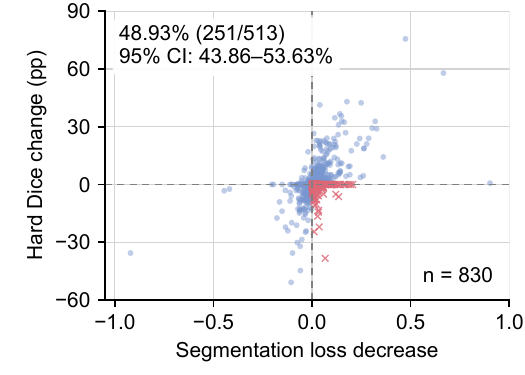}
        \caption{Loss–mask alignment}
        \label{fig:intro_rq_alignment}
    \end{subfigure}\hfill
    \begin{subfigure}[b]{0.49\linewidth}
        \centering
        \includegraphics[width=\linewidth]{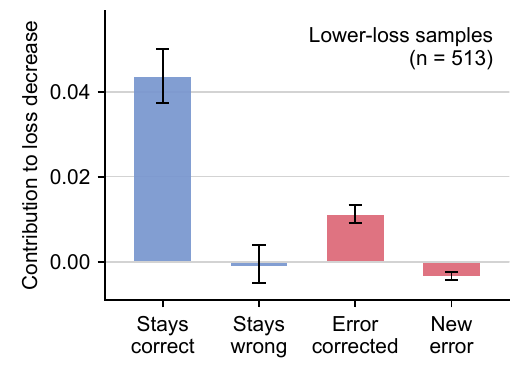}
        \caption{Sources of loss reduction}
        \label{fig:intro_rq_decomposition}
    \end{subfigure}
    \caption{Spatial decodability and optimization diagnostics in a reasoning-enabled medical segmentation baseline.
    (a) Layerwise spatial decoding against a class-conditioned prior.
    (b) Final-layer linear and MLP probes.
    (c) Loss reduction versus Hard Dice gain from SFT steps 600 to 1000 with fixed generated text; 48.93\% of lower-loss samples show no Dice gain (coral crosses).
    (d) Contributions to loss reduction from unchanged (blue) and changed (coral) discrete predictions.}
    \label{fig:intro}
\end{figure}

Medical image segmentation provides the pixel-level delineation required for computer-aided diagnosis, treatment planning, and quantitative disease assessment~\cite{litjens2017survey}. Dedicated segmentation models, including U-Net~\cite{ronneberger2015u}, nnU-Net~\cite{isensee2021nnu}, and vision Transformers~\cite{chen2021transunet}, have substantially advanced this task, while the Segment Anything Model (SAM)~\cite{kirillov2023segment} and its medical adaptations~\cite{ma2024segment, ma2025medsam2} enable segmentation through spatial prompts. However, predefined targets and explicit point or box prompts offer limited support for clinical requests that identify a lesion through its appearance, anatomical context, or diagnostic relevance~\cite{yan2026medreasoner}. Addressing such requests requires both interpreting the intended target and delineating its extent.

Medical multimodal large language models (MLLMs) provide a foundation for interpreting these requests through visual understanding and medical knowledge~\cite{li2023llava, chen2026beyond}. Reasoning segmentation connects this capability to pixel prediction: LISA-style frameworks~\cite{lai2024lisa} use the hidden state of a special \texttt{<seg>} token to condition a segmentation decoder. Recent methods, including MedReasoner~\cite{yan2026medreasoner} and CORE-Seg~\cite{xie2026core}, further incorporate chain-of-thought~\cite{wei2022chain} reasoning to organize clinical evidence and guide localization. Nevertheless, a clinically plausible explanation does not by itself specify an accurate lesion region. Accurate segmentation requires both reading spatial cues from language-conditioned representations and learning how to convert those cues into discrete target regions. These requirements motivate two research questions.

\textbf{RQ1 (Reading Space): How can spatial grounding be strengthened when target spatial attributes are weakly decodable from the \texttt{<seg>} representation?} We examine this question using controlled probes in a reasoning-enabled medical segmentation baseline. As shown in Fig.~\ref{fig:intro}\subref{fig:intro_rq_spatial}, layerwise linear probes for coarse target occupancy remain below a class-conditioned spatial prior. At the final layer, a two-layer MLP improves decoding over a linear probe (Fig.~\ref{fig:intro}\subref{fig:intro_rq_capacity}), indicating that some spatial information is accessible through a more expressive readout.  These findings identify a limitation of linear spatial decoding, rather than an absence of spatial information. They motivate an interface that combines contextual target representations with image features to make spatial cues more accessible to the segmentation decoder.

\textbf{RQ2 (Learning Regions): How can spatial decisions be optimized when continuous loss reduction does not consistently improve discrete masks?} Supervised fine-tuning optimizes continuous objectives such as binary cross-entropy and Soft Dice, whereas evaluation measures overlap after thresholding~\cite{milletari2016v}. Comparing SFT steps 600 and 1000 while fixing each sample's generated text, we find that 48.93\% of the 513 samples with reduced segmentation loss exhibit no improvement in Hard Dice (Fig.~\ref{fig:intro}\subref{fig:intro_rq_alignment}). Within this lower-loss subset, pixels remaining correctly classified contribute more to loss reduction than pixels whose errors are corrected (Fig.~\ref{fig:intro}\subref{fig:intro_rq_decomposition}). Thus, continuous loss can decrease through probability adjustments that leave discrete decisions unchanged, motivating learning signals based on the resulting mask quality. However, a single mask-level reward does not distinguish beneficial local decisions from harmful ones: a sampled mask can recover missing regions while introducing false positives. Effective optimization therefore also requires assigning global quality feedback to individual spatial decisions.

To address these challenges, we propose \textbf{AFFIRM-Seg} (\textbf{AFFI}nity-guided grounding and \textbf{R}einforcement learning for \textbf{M}edical reasoning \textbf{Seg}mentation), a unified framework for spatial grounding and segmentation policy optimization. For RQ1, we introduce \textbf{AffiConn}, which aggregates contextual answer and \texttt{<seg>} representations and establishes their spatial correspondence with image features through learned affinities. The resulting sparse semantic prompts and spatially supervised dense prompts provide complementary guidance for mask prediction. For RQ2, we develop \textbf{Counterfactual Spatial Policy Optimization (CSPO)}. CSPO treats mask generation as a stochastic spatial policy and compares the global Dice rewards of foreground and background decisions at each location while holding the remaining sampled mask fixed. These counterfactual differences provide location-specific learning signals for AffiConn and the segmentation decoder, optimizing expected discrete-mask quality alongside language-policy optimization. Together, AffiConn and CSPO strengthen spatial grounding and improve how segmentation feedback guides local decisions.

Our main contributions are threefold:
\begin{itemize}
    \item We propose \textbf{AffiConn}, a language--segmentation connector that combines answer-aware semantic aggregation with affinity-guided visual modulation. It produces complementary sparse and dense prompts to strengthen the spatial grounding of contextual target representations.

    \item We introduce \textbf{CSPO}, which converts global segmentation rewards into location-specific counterfactual signals. By comparing foreground and background actions within sampled masks, CSPO directly optimizes the spatial policy without additional segmentation-network evaluations.

    \item We extend ComLesion-14K~\cite{xie2026core} to \textbf{ComLesion++-24K}, comprising 24,017 samples from 26 public datasets across 11 anatomical regions and 54 target categories, with broader coverage of challenging targets and abnormal anatomical settings. AFFIRM-Seg achieves \textbf{state-of-the-art performance} on this benchmark, demonstrating the effectiveness of the proposed grounding and policy optimization framework.
\end{itemize}

%% file: sec/2_related_work.tex
\section{Related Work}
\label{sec:related_work}

\subsection{MLLMs for Medical Image Analysis}

Medical MLLMs advance image interpretation through biomedical image--text training~\cite{li2023llava,moor2023med}, medical instruction data~\cite{chen2024towards}, and modeling across modalities and tasks~\cite{tu2024towards,zhang2024generalist,sellergren2026open}, with extensions to volumetric imaging~\cite{wu2025towards,chen2024medblip,bai2024m3d}. Recent work incorporates spatial grounding through region-level annotations~\cite{xie2025medtrinity}, localization and segmentation tasks~\cite{bai2024m3d}, and pixel-grounding experts~\cite{huang2025towards}. Nevertheless, perceptual limitations~\cite{bigverdi2025medblink} motivate examining spatial information at the language--segmentation interface. We investigate its decodability and develop \textbf{AffiConn} to ground contextual language representations in image features.

\begin{figure*}[tbp]
    \centering
    \includegraphics[width=\linewidth]{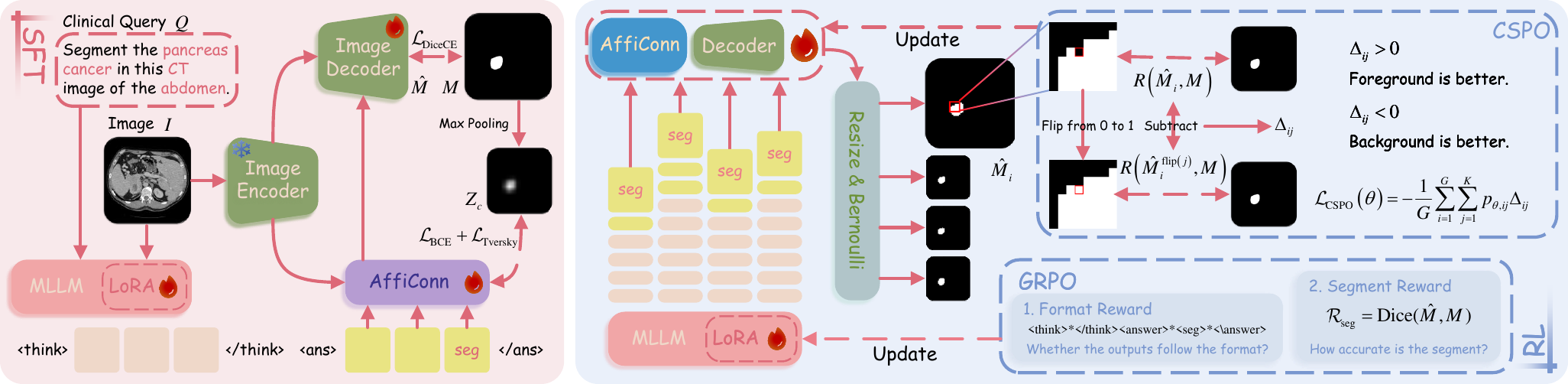}
    \caption{Overview of AFFIRM-Seg. AffiConn connects contextual language representations with visual features for segmentation. Upper: text and segmentation supervision during SFT. Lower: GRPO updates the text policy using format and segmentation rewards, while CSPO updates AffiConn and the segmentation decoder through counterfactual action flips. Flames and snowflakes indicate trainable and frozen modules, respectively.}
    \label{fig:affirmseg}
\end{figure*}

\subsection{Language-Guided Semantic Segmentation}

Language-guided segmentation transfers pretrained vision-language representations to dense prediction~\cite{li2022language,luddecke2022image} and improves referring segmentation through multimodal fusion and text-to-pixel alignment~\cite{yang2022lavt,wang2022cris}. Medical approaches incorporate textual conditioning~\cite{li2023lvit} and support diverse text-prompted targets~\cite{zhao2025foundation,zhao2025large}, while promptable segmentation models provide foundations for language-conditioned mask prediction~\cite{kirillov2023segment,ma2024segment}.

Reasoning segmentation extends explicit target descriptions to queries requiring contextual inference. LISA~\cite{lai2024lisa} introduces a segmentation-token interface, followed by extensions to multi-target reasoning, grounded conversations, and generalized segmentation~\cite{ren2024pixellm,rasheed2024glamm,zhang2024psalm,xia2024gsva}. Optimization beyond supervised tuning includes segmentation-specific preference learning~\cite{zhu2025popen} and reinforcement learning~\cite{liu2025seg,huang2026sam}. In medicine, MedReasoner~\cite{yan2026medreasoner} generates geometric prompts for a segmentation expert, whereas CORE-Seg~\cite{xie2026core} combines a semantic-guided prompt adapter with supervised and reinforcement learning. AFFIRM-Seg strengthens spatial grounding through \textbf{AffiConn}'s answer-aware affinity modeling and introduces \textbf{CSPO} to convert global discrete-mask rewards into location-specific updates through counterfactual action comparisons.

%% file: sec/3_affirmseg.tex
\section{AFFIRM-Seg}
\label{sec:affirmseg}

\subsection{Overall Architecture}

Given a medical image $I$ and a clinical query $Q$, AFFIRM-Seg generates a textual response and a lesion mask (Fig.~\ref{fig:affirmseg}). For $x=(I,Q)$, the multimodal large language model (MLLM) produces a sequence $T$ containing a reasoning trace, an answer, and a \texttt{<seg>} token. AffiConn combines their contextual answer and \texttt{<seg>} representations $h=H_\phi(x,T)$ with frozen image features $V(I)$ to condition the segmentation decoder, producing mask logits $Z_\theta=f_\theta(V(I),h)$. Here, $\phi$ denotes the trainable text-side parameters, and $\theta$ comprises those of AffiConn and the segmentation decoder. Training comprises supervised fine-tuning (SFT) followed by reinforcement learning (RL), with GRPO optimizing the text policy and Counterfactual Spatial Policy Optimization (CSPO) optimizing the segmentation branch. Inference directly produces text and masks without counterfactual reward computation.

\subsection{AffiConn}

\begin{figure}[t]
    \centering
    \includegraphics[width=\linewidth]{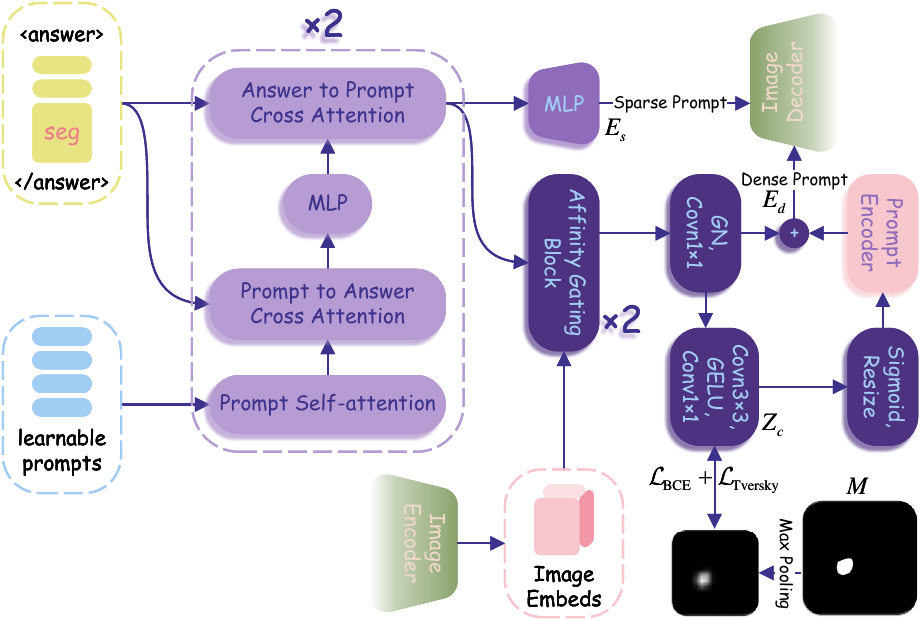}
    \caption{AffiConn generates sparse and dense prompts through answer-aware semantic aggregation and affinity gating, with coarse-mask supervision during SFT.}
    \label{fig:afficonn}
\end{figure}

A single \texttt{<seg>} representation concentrates target semantics in one vector and leaves spatial grounding to the decoder~\cite{lai2024lisa}. AffiConn instead aggregates contextual answer information and aligns it with image features to construct sparse semantic and dense spatial prompts (Fig.~\ref{fig:afficonn}).

\paragraph{Answer-aware semantic aggregation.}
Shared normalization and linear projection map the answer-token representations $h_{\mathrm{ans}}$ and segmentation-token representation $h_{\mathrm{seg}}$ in $h$ into a semantic memory. This memory interacts with $N=4$ learnable prompts through two bidirectional attention blocks, each comprising prompt self-attention, prompt-to-answer cross-attention, a MLP, and answer-to-prompt cross-attention. The resulting semantic prompts $P\in\mathbb{R}^{N\times d}$ are mapped by an MLP to sparse prompts $E_{\mathrm{s}}$ and also guide dense prompt construction.

\paragraph{Affinity Gating Block.}
Let $X=V(I)\in\mathbb{R}^{L\times C}$ denote flattened visual features, where $L=H_vW_v$, and $\bar X=\operatorname{GN}(X)$ their normalized representations. Each block computes prompt-to-image affinities and spatial conditions:
\begin{equation}
\begin{aligned}
A &= \sigma\!\left(
    \frac{K_P(P)K_X(\bar X)^\top}{\sqrt{d_a}}
    \right), \\
S &= \frac{1}{N}A^\top V_P(P).
\end{aligned}
\end{equation}
Here, $K_P$, $K_X$, and $V_P$ are learnable projections, $d_a$ is the matching dimension, and $\sigma$ denotes sigmoid. Unlike normalized attention weights, element-wise sigmoid permits multiple prompts to respond to the same region. The conditions $S$ modulate visual features through
\begin{equation}
\begin{aligned}
X' &= X+\gamma\odot\operatorname{Mix}\left (\bar X\odot\bigl(1+\tanh S\bigr)\right ).
\end{aligned}
\end{equation}
The bounded factor $1+\tanh S\in(0,2)$ adjusts features, $\operatorname{Mix}$ applies local convolutional mixing, and $\gamma$ is a learnable channel-wise residual scale. Two gating blocks update the visual features using the same semantic prompts.

\paragraph{Spatially supervised dense prompts.}
Group normalization and a $1\times1$ convolution map the modulated features to a dense residual $\Delta E$, from which a local convolutional head predicts coarse mask logits $Z_c$. During SFT, a max-pooled ground-truth mask $M$ supervises $Z_c$, preserving foreground signals from small lesions. The final dense prompt is
\begin{equation}
E_{\mathrm{d}}
=
\mathcal{E}_{\mathrm{prompt}}\!\left(
\operatorname{Resize}(\sigma(Z_c))
\right)+\Delta E,
\end{equation}
where $\mathcal{E}_{\mathrm{prompt}}$ is the frozen SAM prompt encoder. The encoded coarse mask provides a regional prior, complemented by the residual features. Together, $E_{\mathrm{s}}$ and $E_{\mathrm{d}}$ condition the decoder to predict $\hat M$.

\subsection{Counterfactual Spatial Policy Optimization}

A global reward cannot distinguish beneficial from harmful local decisions within a sampled mask. CSPO assigns location-specific credit by evaluating how individual action flips affect this reward.

\paragraph{Generation-conditioned spatial policy.}
Given $x=(I,Q)$, we sample $G$ textual responses $T_i$ and extract their contextual answer and \texttt{<seg>} representations $h_i$. For each valid response, the segmentation branch computes
\begin{equation}
\begin{aligned}
z_{\theta,i}
&=\mathcal B\!\left(f_\theta(V(I),h_i)\right),\\
p_{\theta,ij}&=\sigma(z_{\theta,ij}),
\end{aligned}
\end{equation}
where $\mathcal B$ bilinearly resizes and flattens the logits onto an action grid with $K=H_aW_a$ cells. Conditioned on $c_i=(V(I),h_i)$, the factorized Bernoulli spatial policy is
\begin{equation}
\pi_\theta(\hat M_i\mid c_i)
=\prod_{j=1}^{K}
p_{\theta,ij}^{\hat M_{ij}}
(1-p_{\theta,ij})^{1-\hat M_{ij}}.
\end{equation}
We sample one binary mask $\hat M_i$ per valid response and compute its hard Dice reward:
\begin{equation}
R(\hat M_i,M)
=\frac{2\langle U(\hat M_i),M\rangle+\varepsilon}
{\|U(\hat M_i)\|_1+\|M\|_1+\varepsilon},
\end{equation}
where $U$ denotes nearest-neighbor upsampling to the annotation resolution. CSPO maximizes
\begin{equation}
J_i(\theta)=
\mathbb E_{\hat M_i\sim\pi_\theta(\cdot\mid c_i)}
[R(\hat M_i,M)].
\end{equation}

\paragraph{Spatial credit assignment through action flips.}
Flipping cell $j$ from $\hat M_{ij}$ to $1-\hat M_{ij}$ while fixing all other cells yields $\hat M_i^{\mathrm{flip}(j)}$. Its counterfactual contribution is
\begin{equation}
\begin{aligned}
\Delta_{ij}
=(1-2\hat M_{ij})
\cdot\left[
R(\hat M_i^{\mathrm{flip}(j)},M)
-R(\hat M_i,M)
\right].
\end{aligned}
\end{equation}
The factor $1-2\hat M_{ij}$ orients the difference as foreground relative to background: $\Delta_{ij}>0$ favors foreground, and $\Delta_{ij}<0$ favors background. All flips are evaluated against the original sampled mask without accumulating changes.

\paragraph{Conditional policy optimization.}
Analytically summing over each cell's binary action while retaining Monte Carlo sampling over the remaining cells yields
\begin{equation}
\widehat{\nabla_\theta J_i}
=\sum_{j=1}^{K}
\Delta_{ij}\nabla_\theta p_{\theta,ij}.
\end{equation}
For fixed contexts and on-policy masks, this estimator is unbiased when the reward depends on parameters only through the actions and the network is locally differentiable. We implement it through the surrogate loss
\begin{equation}
\mathcal L_{\mathrm{CSPO}}(\theta)
=-\frac{1}{G}\sum_{i=1}^{G}
\sum_{j=1}^{K}p_{\theta,ij}\Delta_{ij}.
\end{equation}
We treat $\Delta_{ij}$ as constant and detach the language representations, passing gradients through $p_{\theta,ij}$ to AffiConn and the segmentation decoder. Invalid responses contribute zero, with averaging over all $G$ responses. Each rollout batch receives one optimizer update. The surrogate implements the gradient estimator at the sampling parameters; its value is not the negative expected Dice.

After computing ground-truth statistics, foreground and intersection counts yield all $K$ counterfactual contributions in $O(K)$ time, without constructing flipped masks, repeating segmentation-network evaluations, or using an additional value network. Details are in the Appendix.

\subsection{Training Objective}

\paragraph{Supervised fine-tuning.}
The text branch learns reference responses through autoregressive cross-entropy $\mathcal L_{\mathrm{CE}}$. The segmentation branch receives final and coarse mask labels:
\begin{equation}
\begin{aligned}
\mathcal L_{\mathrm{mask}}
&=\mathcal L_{\mathrm{BCE}}
+\mathcal L_{\mathrm{Dice}},\\
\mathcal L_{\mathrm{coarse}}
&=\mathcal L_{\mathrm{balanced\text{-}BCE}}
+\mathcal L_{\mathrm{Tversky}}.
\end{aligned}
\end{equation}
The final-mask loss uses differentiable Dice against $M$, while the coarse loss supervises $Z_c$ using the max-pooled target. Foreground-weighted BCE addresses class imbalance, and Tversky loss~\cite{salehi2017tversky} emphasizes false negatives for small-lesion localization. The overall objective is
\begin{equation}
\begin{aligned}
\mathcal L_{\mathrm{SFT}}
=\lambda_{\mathrm{text}}\mathcal L_{\mathrm{CE}}
+\lambda_{\mathrm{mask}}\mathcal L_{\mathrm{mask}}
+\lambda_{\mathrm{coarse}}\mathcal L_{\mathrm{coarse}},
\end{aligned}
\end{equation}
where the $\lambda$ coefficients balance the supervision terms.

\paragraph{Reinforcement learning rewards.}
The MLLM receives format and segmentation rewards. The \textbf{format reward} checks the prescribed structure, correct termination, and a parsable \texttt{<seg>} token, penalizing invalid outputs. Valid responses receive the \textbf{segmentation reward}
\begin{equation}
\mathcal R_{\mathrm{seg}}
=R(\hat M_i,M)
=\operatorname{Dice}_{\varepsilon}
\!\left(U(\hat M_i),M\right),
\end{equation}
whereas invalid responses receive $-1$.

\paragraph{Joint optimization.}
Starting from SFT, GRPO~\cite{shao2024deepseekmath} updates the text-side parameters $\phi$ using relative rewards among responses to the same input, while CSPO updates the segmentation-side parameters $\theta$:
\begin{equation}
\mathcal L_{\mathrm{RL}}
=\mathcal L_{\mathrm{GRPO}}(\phi)
+\mathcal L_{\mathrm{CSPO}}(\theta).
\end{equation}
Text rewards are treated as constants. This stage includes neither SFT losses nor KL regularization. Details are in the Appendix.

%% file: sec/4_experiments.tex
\section{Experiments}
\label{sec:experiments}

\subsection{ComLesion++-24K}
\label{sec:comlesion_pp}


To broaden the coverage of complex lesions and abnormal anatomical settings, we construct ComLesion++-24K by extending ComLesion-14K~\cite{xie2026core} with challenging segmentation samples from three additional datasets:
\begin{itemize}
    \item \textbf{RAOS}~\cite{luo2024rethinking}: We select 8,584 challenging organ segmentation samples from a dataset covering postoperative organ absence and altered anatomy.

    \item \textbf{FairSeg}~\cite{tian2024fairseg}: We select 1,640 challenging SLO fundus samples with optic disc and cup annotations for glaucoma-related structural assessment.

    \item \textbf{autoPET}~\cite{gatidis2022whole}: We add 115 challenging tumor segmentation samples.
\end{itemize}

Following the difficulty-aware filtering framework of ComLesion, we estimate segmentation difficulty using the mean Dice score of UNet++~\cite{zhou2019unet++}, Swin-Unet~\cite{cao2022swin}, and TransUNet~\cite{chen2021transunet}, and adaptively select hard samples through Clauset-based power-law tail fitting~\cite{clauset2009power} and Kneedle knee-point detection~\cite{satopaa2011finding}. Combining 10,339 additional samples with original 13,678 samples yields 24,017 samples in total. Details are in the Appendix.

\begin{table*}[ht]
\centering
\caption{Comparison on ComLesion++ and U-MRG-14K.
Results are reported in percentages. WH means Whole Body. $\uparrow$ / $\downarrow$ indicate higher / lower is better. The best results in each column are bold and shaded in dark pink; the second-best results are shaded in light pink. $\dagger$ denotes models trained on the corresponding dataset.}
\label{tab:comparison}
\scriptsize
\setlength{\tabcolsep}{4.6pt}
\begin{tabular*}{\textwidth}{@{\extracolsep{\fill}}l*{13}{c}|*{3}{c}}
\toprule
\multirow{3}{*}{Method}
& \multicolumn{13}{c}{ComLesion++}
& \multicolumn{3}{|c}{U-MRG-14K} \\
\cmidrule(lr){2-14}\cmidrule(lr){15-17}
& \multicolumn{3}{c}{Overall Performance (\%)}
& \multicolumn{10}{c}{Anatomy-specific Dice (\%)}
& \multicolumn{3}{|c}{Overall Performance (\%)}\\
\cmidrule(lr){2-4}\cmidrule(lr){5-14}\cmidrule(lr){15-17}
& Dice $\uparrow$ & IoU $\uparrow$ & Fail $\downarrow$
& WH & Head & Abd. & Eye & Lung
& Neck & Skin & Heart & Foot & Breast
& Dice $\uparrow$
& IoU $\uparrow$
& Fail $\downarrow$ \\
\midrule

\multicolumn{17}{c}{\textit{Conventional Segmentation Models}} \\
\midrule
U-Net++\textsuperscript{\dag}
& 32.14 & 24.11 & 32.88
& 16.76 & \best{39.74} & 39.39 & 29.43 & 42.25
& 56.49 & 60.23 & \best{26.90} & 46.95 & 52.46
& 42.00 & 31.72 & 15.69 \\

TransUNet\textsuperscript{\dag}
& 32.99 & 24.67 & 30.52
& 18.39 & \second{39.71} & 39.26 & 31.07 & 39.12
& 56.43 & 71.22 & 23.84 & \best{52.64} & 53.32
& 44.51 & 34.17 & 15.77 \\

Swin-Unet\textsuperscript{\dag}
& 26.24 & 18.72 & 32.64
& 13.24 & 32.33 & 29.35 & 27.42 & 31.99
& 44.00 & 63.76 & 21.00 & 34.02 & 45.23
& 41.04 & 30.78 & 15.24 \\

nnU-Net\textsuperscript{\dag}
& 26.75 & 21.19 & 51.99
& 11.12 & 24.11 & 33.05 & 23.34 & 42.79
& \best{72.08} & \best{78.48} & 0.00 & \second{50.44} & 63.03
& 38.96 & 30.96 & 32.18 \\

\midrule
\multicolumn{17}{c}{\textit{General MLLMs}} \\
\midrule
QWen3-VL 4B
& 13.94 & 9.95 & 49.52
& 7.22 & 7.58 & 7.85 & 27.96 & 14.81
& 33.07 & 59.30 & 5.45 & 33.92 & 73.39
& 32.21 & 27.06 & 40.12 \\

QWen3-VL 8B
& 14.76 & 10.50 & 47.57
& 8.20 & 10.04 & 8.13 & 28.18 & 11.74
& 36.14 & 57.09 & 4.86 & 42.56 & \best{75.15}
& 31.35 & 26.08 & 39.92 \\

QWen3-VL 30B A3B
& 16.53 & 11.76 & 35.30
& 13.29 & 10.70 & 9.49 & 25.93 & 12.97
& 32.59 & 57.89 & 1.77 & 40.45 & 69.10
& 31.71 & 26.48 & 39.31 \\

QWen3.8 27B
& 18.18 & 12.97 & 41.64
& 16.89 & 6.74 & 11.75 & 27.41 & 20.80
& 33.06 & 58.31 & 4.77 & 25.77 & 63.84
& 35.48 & 30.25 & 36.90 \\

InternVL3.5 8B
& 27.00 & 20.26 & 33.41
& 30.53 & 20.56 & 14.03 & 28.28 & 25.98
& 39.12 & 59.02 & 5.70 & 31.49 & 66.72
& 33.35 & 28.62 & 44.72 \\

GLM-4.6V-Flash (9B)
& 17.90 & 12.81 & 37.87
& 16.03 & 11.61 & 11.02 & 26.54 & 13.35
& 33.44 & 57.43 & 4.49 & 30.74 & 55.93
& 30.56 & 25.64 & 41.85 \\

Kimi-VL-A3B (16B)
& 7.85 & 5.15 & 57.80
& 2.91 & 9.22 & 3.10 & 11.92 & 7.34
& 19.77 & 37.17 & 0.19 & 19.98 & 24.58
& 15.54 & 11.67 & 54.23 \\

\midrule
\multicolumn{17}{c}{\textit{Medical-Specific MLLMs}} \\
\midrule
MedGemma-1.5-4B
& 9.12 & 5.79 & 46.23
& 4.63 & 9.66 & 2.89 & 12.10 & 8.86
& 26.68 & 41.89 & 1.20 & 4.30 & 35.30
& 15.54 & 11.73 & 53.95 \\

Lingshu-7B
& 8.27 & 5.42 & 62.34
& 6.93 & 3.43 & 5.58 & 11.49 & 6.94
& 25.23 & 25.47 & 0.66 & 18.16 & 42.89
& 18.10 & 13.66 & 49.96 \\

HuatuoGPT-o1-8B
& 4.85 & 2.91 & 60.69
& 3.54 & 3.45 & 1.92 & 7.35 & 5.06
& 13.75 & 15.99 & 0.59 & 1.95 & 20.61
& 10.90 & 7.89 & 59.15 \\

\midrule
\multicolumn{17}{c}{\textit{Grounding-Specific MLLMs}} \\
\midrule
Seg-Zero-7B
& 11.23 & 7.72 & 37.39
& 7.49 & 5.55 & 4.92 & 25.29 & 3.68
& 27.53 & 49.57 & 3.24 & 26.99 & 61.60
& 25.61 & 19.89 & 33.10 \\

MedPLIB\textsuperscript{\dag}
& 39.81 & 29.40 & \best{9.27}
& 36.76 & 35.07 & 40.92 & 32.67 & 43.42
& 60.33 & \second{75.69} & \second{24.56} & 47.99 & \second{74.59}
& 47.53 & 40.89 & 24.76 \\

MediSee\textsuperscript{\dag}
& 32.85 & 23.29 & 14.67
& 27.42 & 29.71 & 36.75 & 27.34 & 36.14
& 52.65 & 69.37 & 12.81 & 45.76 & 68.79
& \second{50.17} & \second{42.47} & 19.92 \\

LISA\textsuperscript{\dag}
& 26.65 & 18.93 & 20.27
& 12.05 & 28.48 & 33.85 & 25.32 & 38.86
& 48.85 & 73.93 & 7.19 & 25.80 & 72.95
& 41.61 & 31.73 & \best{13.83} \\

MedReasoner-7B
& 3.37 & 2.27 & 76.49
& 1.10 & 1.36 & 1.08 & 1.68 & 4.63
& 15.47 & 26.67 & 0.44 & 5.00 & 42.94
& 39.02 & 32.94 & 33.91 \\

LENS\textsuperscript{\dag}
& 27.47 & 19.72 & 25.50
& 15.18 & 26.31 & 33.68 & 27.80 & 38.09
& 47.78 & 73.69 & 5.71 & 33.17 & 69.65
& 34.43 & 26.10 & 22.82 \\

CORE-Seg (3B)
& 22.93 & 17.08 & 44.19
& 1.81 & 31.48 & 39.84 & 10.12 & 40.48
& 47.85 & 74.51 & 8.33 & 38.90 & 71.06
& 18.16 & 14.56 & 52.58 \\

\midrule
\textbf{AFFIRM-Seg (3B) w/o RL}
& 37.98 & 28.28 & 17.72 
& 36.24 & 33.30 & 40.77 & 30.56 & 37.56 
& 60.91 & 64.18 & 19.02 & 45.45 & 71.46 
& 41.44 & 34.85 & 27.74 \\

\textbf{AFFIRM-Seg (3B)}
& \second{46.82} & \second{35.55} & \second{10.90} 
& \second{47.51} & 39.63 & \second{45.19} & \second{44.05} & \best{46.26} 
& \second{65.80} & 74.67 & 21.93 & 46.74 & 70.71 
& 47.79 & 38.71 & \second{15.04} \\

\textbf{AFFIRM-Seg (8B) w/o RL}
& 40.28 & 30.33 & 17.82
& 40.95 & 34.70 & 41.91 & 37.05 & 35.10
& 55.76 & 66.83 & 15.06 & 26.14 & 70.82
& 47.78 & 40.76 & 20.65 \\

\textbf{AFFIRM-Seg (8B)}
& \best{47.17} & \best{35.83} & 11.00
& \best{48.50} & 39.01 & \best{45.73} & \best{45.25} & \second{46.11}
& 65.29 & 73.62 & 19.97 & 46.30 & 72.09
& \best{51.46} & \best{43.33} & 16.45 \\

\bottomrule
\end{tabular*}%
\end{table*}

\subsection{Experimental Setup}

\paragraph{Datasets.}
We conduct experiments on ComLesion++-24K and U-MRG-14K~\cite{yan2026medreasoner}. The former contains 19,853 training and 4,164 test samples. The latter targets medical reasoning grounding from implicit clinical queries, for which we use the released splits of 12,309 training and 2,480 test samples. All quantitative results are reported on the respective test sets.

\paragraph{Evaluation Metrics.}
We evaluate segmentation using \textbf{Dice}, \textbf{IoU}, and \textbf{failure rate (Fail)}. \textbf{Dice} and \textbf{IoU} measure the overlap between predicted and ground-truth masks, while \textbf{Fail} denotes the proportion of samples with both scores equal to zero. We additionally report anatomy-specific Dice on ComLesion++-24K. All metrics are averaged over samples and reported as percentages.

\paragraph{Baselines.}
We compare four categories of methods: conventional segmentation models, including U-Net++~\cite{zhou2019unet++}, TransUNet~\cite{chen2021transunet}, Swin-Unet~\cite{cao2022swin}, and nnU-Net~\cite{isensee2021nnu}; general models, including the Qwen3-VL family~\cite{bai2025qwen3}, Qwen3.8~\cite{qwen38}, InternVL3.5~\cite{wang2025internvl3}, GLM-4.6V-Flash~\cite{hong2025glm}, and Kimi-VL~\cite{team2025kimi}; medical-domain models, including MedGemma~\cite{sellergren2025medgemma}, Lingshu~\cite{xu2026lingshu}, and HuatuoGPT-o1~\cite{chen2024huatuogpt}; and grounding and segmentation methods, including Seg-Zero~\cite{liu2025seg}, MedPLIB~\cite{huang2025towards}, MediSee~\cite{tong2025medisee}, LISA~\cite{lai2024lisa}, MedReasoner~\cite{yan2026medreasoner}, LENS~\cite{zhu2026lens}, and CORE-Seg~\cite{xie2026core}. General and medical-domain grounding baselines use MedSAM2~\cite{ma2025medsam2} to convert predicted boxes into masks. The symbol $\dagger$ denotes local implementations or adaptations trained on the target dataset. Details are in the Appendix.

\paragraph{Implementation Details.}
We use Qwen2.5-VL-3B-Instruct and Qwen3-VL-8B-Instruct~\cite{bai2025qwen3} as the MLLM backbones for the 3B and 8B variants, respectively, both paired with MedSAM2~\cite{ma2025medsam2}. All \textbf{ablation studies} use the 8B variant. SFT runs for two epochs with CoT, with $(\lambda_{\mathrm{text}},\lambda_{\mathrm{mask}},\lambda_{\mathrm{coarse}})=(0.1,1.0,0.3)$. The SFT learning rates are $2\times10^{-5}$ for the text policy, $10^{-4}$ for AffiConn, and $10^{-5}$ for the mask decoder; the MedSAM2 image and prompt encoders remain frozen. Starting from the SFT checkpoints, RL runs for one epoch with 4 responses per query. GRPO updates the text policy, while CSPO updates AffiConn and the mask decoder with gradients stopped at the text representations. RL uses neither SFT losses nor KL regularization. Inference requires only the image and query. Details are in the Appendix.

\subsection{Medical Reasoning Segmentation Results}
\label{sec:main_results}

Table~\ref{tab:comparison} shows that AFFIRM-Seg (8B) achieves the highest overall Dice and IoU on both datasets. Its advantage is particularly pronounced on ComLesion++, where it exceeds MedPLIB~\cite{huang2025towards} by 7.36 Dice points, compared with a 1.29-point gain over MediSee~\cite{tong2025medisee} on U-MRG-14K~\cite{yan2026medreasoner}. This highlights its strength in segmenting lesions and abnormal anatomy across diverse imaging settings. The gap between general or medical-specific MLLMs and segmentation-oriented methods further emphasizes the importance of translating multimodal representations into spatially precise predictions. Policy optimization improves both mask overlap and localization reliability across model sizes. For the 3B model, RL increases Dice by 8.84 points on ComLesion++ and 6.35 points on U-MRG-14K, while reducing Fail by 6.82 and 12.70 points, respectively. The 8B model exhibits the same trend. After RL, the 3B model approaches the 8B model's Dice on ComLesion++ and achieves lower failure rates on both datasets, showing that spatial policy optimization benefits smaller backbones as well as larger models. The anatomical breakdown reveals broad improvements: RL raises Dice in all ten groups for the 8B model and nine for the 3B model. AFFIRM-Seg achieves the highest Dice in whole body, abdomen, eye, and lung, with the 3B variant leading in lung segmentation. The largest gains span different structures---foot and lung for 8B, and eye and whole body for 3B---showing that benefits across anatomical settings. Together, these results support combining semantic--spatial integration with text and spatial policy optimization to improve medical segmentation accuracy and reduce complete localization failures.

\subsection{Ablation Study}
\paragraph{Ablation Study on AffiConn.}

\begin{table}[t]
    \centering
    \caption{Connector comparison and component ablation of AffiConn on ComLesion++. All results are evaluated after SFT.}
    \label{tab:afficonn_ablation}

    \scriptsize
    \setlength{\tabcolsep}{5.5pt}
    \begin{tabular*}{\columnwidth}{ccccc}
        \toprule
        \multicolumn{3}{c}{Connector}
        & Dice (\%)$\uparrow$
        & IoU (\%)$\uparrow$ \\
        \midrule
        \multicolumn{3}{c}{MLP}
        & 26.65 & 18.93 \\
        \multicolumn{3}{c}{Semantic-Guided Prompt Adapter}
        & 27.29 & 19.66 \\
        \midrule
        \multicolumn{5}{c}{\textit{AffiConn Component Ablation}} \\
        \midrule
        \shortstack{Affinity Gating Block}
        & Answer Input
        & $\mathcal L_{\mathrm{coarse}}$
        & Dice (\%)$\uparrow$
        & IoU (\%)$\uparrow$ \\
        \midrule
        \checkmark & &
        & 37.64 & 28.36 \\
        \checkmark & & \checkmark
        & 38.83 & 29.17 \\
        & \checkmark &
        & 38.37 & 29.01 \\
        \checkmark & \checkmark &
        & \second{38.84} & \second{29.37} \\
        \checkmark & \checkmark & \checkmark
        & \best{40.28} & \best{30.33} \\
        \bottomrule
    \end{tabular*}
\end{table}

Table~\ref{tab:afficonn_ablation} compares alternative connectors and examines the components of AffiConn. The Semantic-Guided Prompt Adapter from CORE-Seg~\cite{xie2026core} processes the \texttt{<seg>} representation through residual MLP blocks and attention pooling to produce a single sparse prompt. Its modest improvement over the MLP connector contrasts with AffiConn's stronger performance, highlighting the value of spatially conditioning the segmentor beyond transforming a compact semantic representation. Within AffiConn, answer input improves segmentation by exposing contextual representations beyond the \texttt{<seg>} token, while the Affinity Gating Block provides gains both with and without answer input. These improvements indicate complementary benefits from richer semantic context and spatial feature modulation. Coarse-mask supervision further strengthens both configurations, with a larger Dice gain when answer input is present (1.44 versus 1.19 points), suggesting that explicit spatial guidance helps convert answer semantics into accurate masks. Together, the three components improve Dice and IoU over the base MLP configuration by 13.63 and 11.40 points, respectively.

\paragraph{Ablation Study on Reinforcement Learning.}
Table~\ref{tab:rl_ablation} highlights the complementary roles of text-side and segmentation-side optimization. GRPO~\cite{shao2024deepseekmath} resolves invalid generation but provides limited segmentation gains, suggesting well-formed responses do not necessarily imply accurate localization. Our mask-level SCST adaptation~\cite{rennie2017self} uses a self-critical baseline and a clipped surrogate to update the connector and decoder, improving segmentation without updating the text policy. CSPO achieves higher accuracy at the same output validity. Combining GRPO and CSPO improves Dice to 47.17\% and reduces the failure rate to 11.00\%, supporting jointly optimizing generation reliability and mask prediction.

\begin{table}[tbp]
    \centering
    \caption{Ablation of reinforcement learning objectives on
    ComLesion++. Valid outputs denote responses satisfying the
    evaluation protocol.}
    \label{tab:rl_ablation}

    \scriptsize
    \setlength{\tabcolsep}{4.8pt}
    \begin{tabular*}{\columnwidth}{lcccc}
        \toprule
        Method
        & Dice (\%)$\uparrow$
        & IoU (\%)$\uparrow$
        & Fail (\%)$\downarrow$
        & Valid Outputs$\uparrow$ \\
        \midrule
        AFFIRM-Seg w/o RL
        & 40.28 & 30.33 & 17.82 & 4023/4164 \\
        \quad + GRPO only
        & 41.82 & 31.47 & 14.96 & \best{4164/4164} \\
        \quad + SCST only
        & 42.62 & 32.05 & 15.90 & 4012/4164 \\
        \quad + CSPO only
        & \second{45.31} & \second{34.40} & \second{14.22} & 4012/4164 \\
        \midrule
        \textbf{AFFIRM-Seg}
        & \best{47.17} & \best{35.83} & \best{11.00} & \second{4163/4164} \\
        \bottomrule
    \end{tabular*}
\end{table}

\paragraph{Segmentation Backbones and Prompting Strategies.}

\begin{table}[t]
    \centering
    \caption{Comparison of segmentation backbones and prompting strategies. Results are reported as Dice/IoU (\%).}
    \label{tab:sam_ablation}

    \scriptsize
    \begin{tabular*}{\columnwidth}{lccc}
        \toprule
        \multirow{2}{*}{Method}
        & \multicolumn{2}{c}{Geometric Prompts}
        & \multirow{2}{*}{Answer+\texttt{<seg>} w/AffiConn} \\
        \cmidrule(lr){2-3}
        & Points & BBoxes & \\
        \midrule
        SAM-Med2D
        & 18.79/13.37 & 14.12/9.93 & \second{31.69}/22.06 \\
        SAM 2.1
        & 10.37/7.25 & 12.66/8.82 & 30.50/\second{22.45} \\
        MedSAM2
        & 17.21/13.00 & 13.46/9.46 & \best{40.28/30.33} \\
        \bottomrule
    \end{tabular*}
\end{table}

Table~\ref{tab:sam_ablation} compares geometric prompting with AffiConn-based semantic conditioning across segmentation backbones. AffiConn achieves higher Dice than point or box prompting with both SAM 2.1~\cite{ravi2025sam} and MedSAM2~\cite{ma2025medsam2}, suggesting that contextual answer representations provide useful segmentation information beyond explicit spatial coordinates. With AffiConn, MedSAM2 outperforms SAM 2.1 by 9.78 points, whereas SAM-Med2D~\cite{cheng2023sammed2d} performs best under geometric prompting. This ranking change indicates that backbone performance depends on the conditioning strategy: a stronger geometric prompting baseline does not necessarily identify the best backbone for semantic integration. The MedSAM2--AffiConn combination achieves the highest Dice of 40.28\% among the configurations.

\begin{figure*}[htbp]
    \centering
    \includegraphics[width=\linewidth]{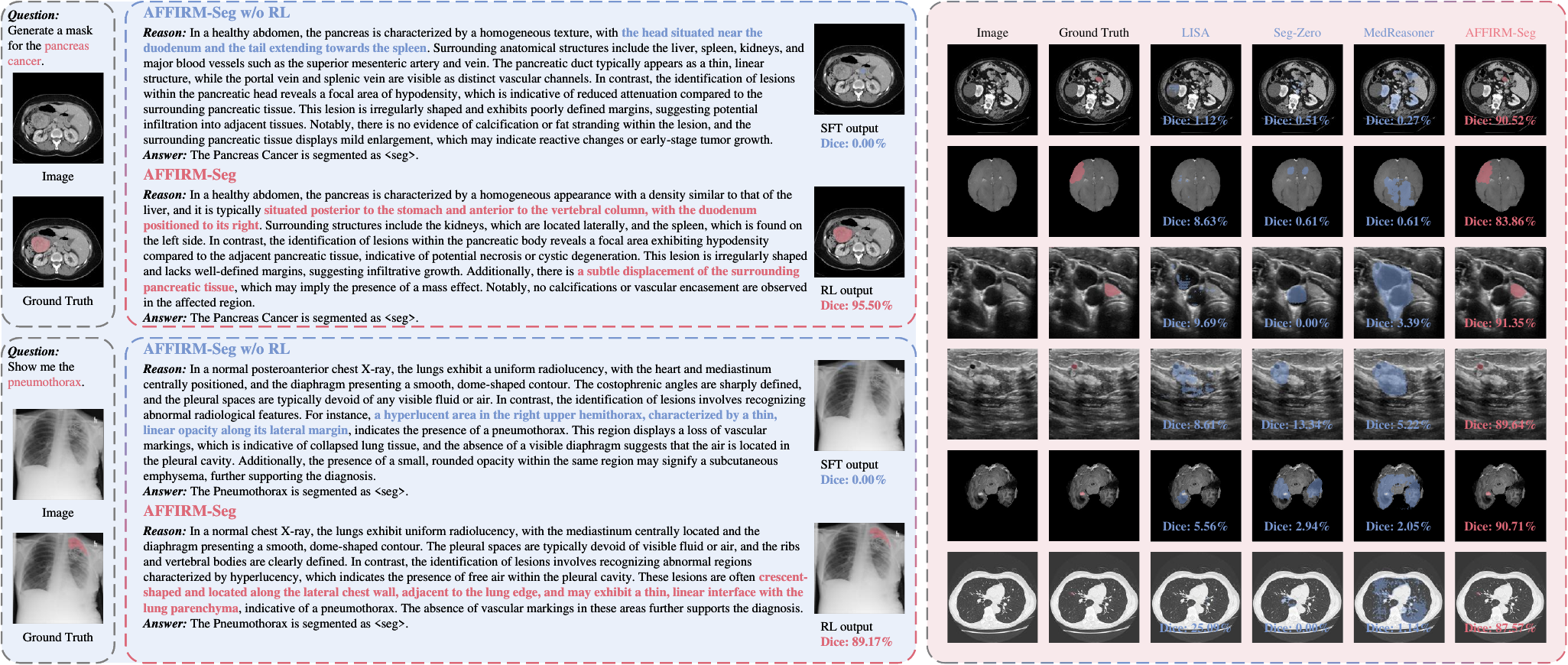}
    \caption{Qualitative comparisons.
     Left: reasoning and segmentation before and after RL
    for pancreatic cancer and pneumothorax.
    Right: six examples comparing AFFIRM-Seg with LISA,
    Seg-Zero, and MedReasoner across CT, MRI, and ultrasound.
    Ground truth and AFFIRM-Seg predictions are pink;
    SFT and baseline predictions are blue.
    Dice scores are reported per case.}
    \label{fig:case}
\end{figure*}

\subsection{Analysis}

\paragraph{Qualitative Results.}
Figure~\ref{fig:case} compares segmentation before and after RL. In the pancreatic cancer and pneumothorax cases, SFT generates relevant clinical descriptions but predicts outside the annotated targets; RL improves both localization and delineation. The pneumothorax case illustrates that an explicit textual location does not ensure accurate segmentation. Across the six additional examples, AFFIRM-Seg follows the annotated target locations and shapes more closely than LISA~\cite{lai2024lisa}, Seg-Zero~\cite{liu2025seg}, and MedReasoner~\cite{yan2026medreasoner}, which exhibit misplaced predictions, incomplete coverage, or excessive expansion.

\begin{figure}[t]
    \centering
    \begin{subfigure}[b]{0.49\linewidth}
        \centering
        \includegraphics[width=\linewidth]
        {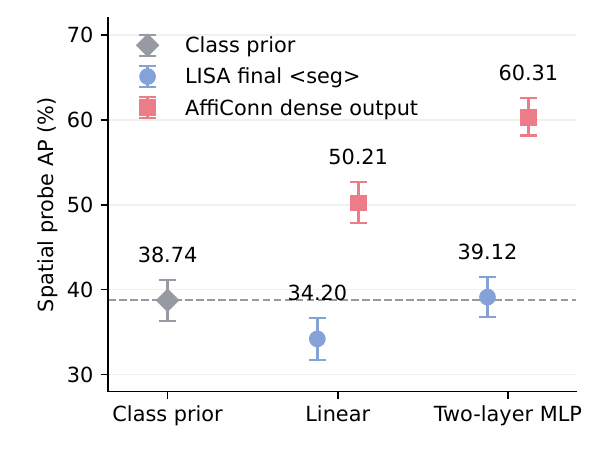}
        \caption{Spatial probes}
        \label{fig:analysis_spatial_probe}
    \end{subfigure}\hfill
    \begin{subfigure}[b]{0.49\linewidth}
        \centering
        \includegraphics[width=\linewidth]
        {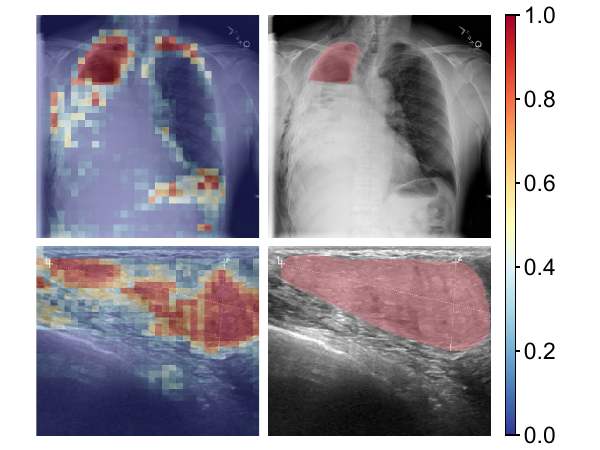}
        \caption{Affinity and ground truth}
        \label{fig:analysis_affinity}
    \end{subfigure}

    \medskip
    \begin{subfigure}[b]{0.49\linewidth}
        \centering
        \includegraphics[width=\linewidth]
        {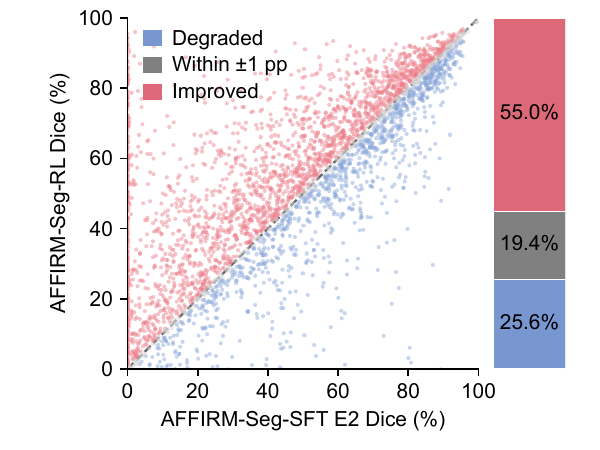}
        \caption{Per-sample changes}
        \label{fig:analysis_sample_improvement}
    \end{subfigure}\hfill
    \begin{subfigure}[b]{0.49\linewidth}
        \centering
        \includegraphics[width=\linewidth]
        {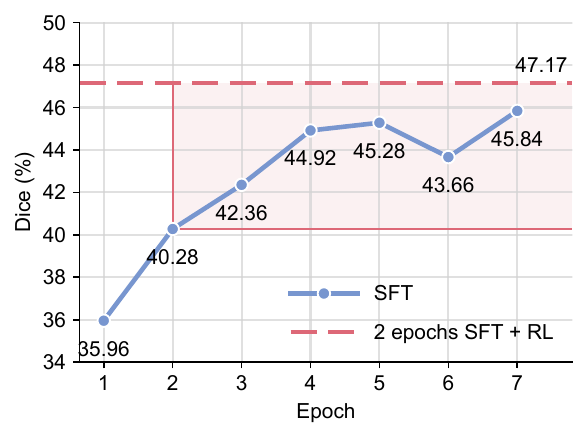}
        \caption{SFT checkpoints and RL}
        \label{fig:analysis_training_trajectories}
    \end{subfigure}

    \caption{Spatial grounding (RQ1; a--b) and optimization outcomes (RQ2; c--d). Probe error bars denote 95\% image-group bootstrap confidence intervals; affinities are averaged over four prompts without smoothing.}
    \label{fig:grounding_optimization}
\end{figure}

\paragraph{RQ1: Spatial Grounding and Decodability.}
Figure~\ref{fig:analysis_spatial_probe} examines how readily spatial information can be decoded from AffiConn's fused features. Using the same diagnostic split, occupancy targets, and matched probe parameter counts, AffiConn outperforms the LISA-style baseline's final \texttt{<seg>} representation with both linear and MLP readouts. The linear-probe advantage indicates directly accessible spatial information, while the stronger MLP result suggests additional information recoverable through nonlinear readout. Both exceed the class-conditioned spatial prior, supporting spatial decodability beyond typical class layouts. Figure~\ref{fig:analysis_affinity} complements these results with second-layer affinities from the RL model, showing elevated responses over annotated targets and surrounding regions. These maps reflect spatially selective feature weighting rather than foreground probability. Together, the probe and visualization results support accessible spatial information in AffiConn's fused representation.

\paragraph{RQ2: Per-Sample Gains and Continued SFT.}
Figure~\ref{fig:analysis_sample_improvement} compares the epoch-2 SFT model with the RL endpoint on all test samples using a common generation-validity rule. With a $\pm1$-percentage-point tolerance, RL improves 55.0\% of samples and degrades 25.6\%, showing broad but nonuniform gains. These gains reflect the complete RL-trained system, including generation validity and segmentation. Figure~\ref{fig:analysis_training_trajectories} shows that continued SFT improves overall but fluctuates across epochs. The RL endpoint reaches 47.17\% Dice, exceeding the best evaluated SFT checkpoint by 1.33 percentage points. Together, these results support improved discrete-mask quality under the evaluated RL recipe, with unmatched training budgets.

%% file: sec/5_conclusion.tex
\section{Conclusion}
\label{sec:conclusion}

We presented AFFIRM-Seg, which combines affinity-guided grounding with counterfactual spatial policy optimization for medical reasoning segmentation. AffiConn aligns contextual answer representations with image features, while CSPO assigns global segmentation rewards to local spatial decisions. Experiments on ComLesion++-24K and U-MRG-14K demonstrate improved segmentation performance and the complementary benefits of these components. Future work could investigate which aspects of contextual language representations causally influence spatial predictions. Controlled interventions on answer semantics and visual evidence could help distinguish information that determines the predicted region from information that merely accompanies it. This would clarify how clinical reasoning contributes to segmentation and whether the generated explanation reflects the evidence used for localization.

%% file: sec/llm.tex
\section*{LLM Usage Statement}
Large language models (LLMs) were used to assist with language polishing and code implementation during the preparation of this work. All core research ideas and scientific figures were developed and produced by the authors. The authors reviewed and verified all LLM-assisted content and take full responsibility for the final manuscript.

%% file: sec/X_suppl.tex
\clearpage
\setcounter{page}{1}
\maketitlesupplementary

\section{CSPO: Gradient Derivation and Efficient Dice Computation}
\label{app:cspo}

\subsection{Unbiased Gradient of the Conditional Expected Reward}

Fix a valid response $i$, its context $c_i=(V(I),h_i)$, and the ground-truth mask $M$. The language representation $h_i$ is detached during the CSPO update. Let $\widehat M_i\sim\pi_\theta(\cdot\mid c_i)$ be a mask sampled from the factorized Bernoulli policy in Eq.~(5) of the main paper. We write $\widehat M_{i,-j}$ for all sampled actions except the one at cell $j$.

For $a\in\{0,1\}$, let $\widehat M_i^{\,j\leftarrow a}$ denote the sampled mask with cell $j$ set to $a$ and all other cells held fixed. Define the counterfactual reward:
\begin{equation}
    Q_{ij}(a)
    = R\bigl(\widehat M_i^{\,j\leftarrow a},M\bigr).
\end{equation}
Flipping cell $j$ gives
$\widehat M_i^{\,\mathrm{flip}(j)}
=\widehat M_i^{\,j\leftarrow 1-\widehat M_{ij}}$.
The signed flip reward difference in Eq.~(8) of the main paper can therefore be written as:
\begin{equation}
\begin{aligned}
    \Delta_{ij}
    &= (1-2\widehat M_{ij})
       \Bigl[
           R\bigl(\widehat M_i^{\,\mathrm{flip}(j)},M\bigr)
           - R(\widehat M_i,M)
       \Bigr] \\
    &= Q_{ij}(1)-Q_{ij}(0).
\end{aligned}
\label{eq:app-cspo-delta}
\end{equation}
The factor $1-2\widehat M_{ij}$ orients both possible flips as the reward of foreground relative to background. Thus, for fixed $\widehat M_{i,-j}$, $\Delta_{ij}$ has the same value for either sampled action at cell $j$.

To derive Eq.~(9) of the main paper, let $J_i(\theta)= \mathbb E_{\widehat M_i\sim\pi_\theta(\cdot\mid c_i)} [R(\widehat M_i,M)]$. All expectations below are taken at fixed $c_i$ and $M$. Because the action space is finite and the reward has no explicit dependence on $\theta$, we can differentiate the finite sum defining $J_i$. Treating the logits as separate coordinates and differentiating the Bernoulli log probability gives:
\begin{equation}
\begin{aligned}
    \frac{\partial J_i}{\partial z_{\theta,ij}}
    &=
    \mathbb E\!\left[
        R(\widehat M_i,M)
        \frac{\partial\log\pi_\theta(\widehat M_i\mid c_i)}
             {\partial z_{\theta,ij}}
    \right] \\
    &=
    \mathbb E\!\left[
        R(\widehat M_i,M)
        (\widehat M_{ij}-p_{\theta,ij})
    \right].
\end{aligned}
\label{eq:app-cspo-score}
\end{equation}
Define $S_{ij}=R(\widehat M_i,M)(\widehat M_{ij}-p_{\theta,ij})$. By factorization, the conditional distribution of $\widehat M_{ij}$ given $\widehat M_{i,-j}$ is $\operatorname{Bernoulli}(p_{\theta,ij})$. Summing over the two possible actions at cell $j$ yields:
\begin{equation}
\begin{aligned}
    \mathbb E[S_{ij}\mid\widehat M_{i,-j}]
    &=
    p_{\theta,ij}(1-p_{\theta,ij})Q_{ij}(1) \\
    &\quad
    -(1-p_{\theta,ij})p_{\theta,ij}Q_{ij}(0) \\
    &=
    p_{\theta,ij}(1-p_{\theta,ij})\Delta_{ij}.
\end{aligned}
\label{eq:app-cspo-conditional-score}
\end{equation}
Taking the expectation over $\widehat M_{i,-j}$ and applying the chain rule at a differentiable point of the segmentation network gives:
\begin{equation}
\begin{aligned}
    \nabla_\theta J_i(\theta)
    &=
    \sum_{j=1}^{K}
    \mathbb E[\Delta_{ij}]\,
    p_{\theta,ij}(1-p_{\theta,ij})
    \nabla_\theta z_{\theta,ij} \\
    &=
    \mathbb E\!\left[
        \sum_{j=1}^{K}\Delta_{ij}\nabla_\theta p_{\theta,ij}
    \right].
\end{aligned}
\label{eq:app-cspo-unbiased}
\end{equation}
Thus, evaluating the sum inside the expectation on one on-policy mask gives an unbiased estimator of $\nabla_\theta J_i(\theta)$. The sum accounts for the dependence of all logits on the shared parameters $\theta$.

Equation~\eqref{eq:app-cspo-conditional-score} also identifies the source of variance removed by conditioning. By the law of total variance, the conditional estimator for a single logit has variance no greater than that of $S_{ij}$. This guarantee is coordinate-wise. The conditioning set differs across cells, so variance reduction along every direction of the shared parameter gradient does not follow from this result.

\paragraph{Surrogate loss.}
Let $\theta_0$ denote the parameters used to sample the masks, $\mathcal V\subseteq\{1,\ldots,G\}$ the indices of valid responses, and $\Delta_{ij}^{(0)}$ the signed flip reward differences computed from those samples. The loss in Eq.~(10) of the main paper can be written as:
\begin{equation}
    \mathcal L_{\mathrm{CSPO}}(\theta;\theta_0)
    =
    -\frac{1}{G}
    \sum_{i\in\mathcal V}\sum_{j=1}^{K}
    p_{\theta,ij}\operatorname{sg}\!\bigl(\Delta_{ij}^{(0)}\bigr),
    \label{eq:app-cspo-surrogate}
\end{equation}
where $\operatorname{sg}$ denotes stop-gradient. Invalid responses contribute zero, with the denominator fixed at $G$. Conditional on the sampled text responses, Eq.~\eqref{eq:app-cspo-unbiased} implies that the negative gradient of Eq.~\eqref{eq:app-cspo-surrogate}, evaluated at $\theta=\theta_0$, is an unbiased estimator of the gradient of $G^{-1}\sum_{i\in\mathcal V}J_i(\theta)$ at $\theta_0$. This identity concerns the gradient at the sampling parameters. The surrogate value itself need not equal the negative expected Dice.

\subsection{Exact Counterfactual Dice from Pixel Counts}

Let $\Omega$ be the annotation pixel grid and let $\rho:\Omega\to\{1,\ldots,K\}$ be the index map of the nearest-neighbor operator $U$, so that $U(\widehat M_i)_u=\widehat M_{i,\rho(u)}$. For each action cell $j$, define its pixel count $n_j$ and its ground-truth foreground count $t_j$ as:
\begin{equation}
    n_j=\sum_{u:\rho(u)=j}1,
    \qquad
    t_j=\sum_{u:\rho(u)=j}M_u.
\end{equation}
These counts use the annotation grid directly. They allow cells to cover unequal numbers of pixels and to contain both foreground and background pixels. The total target foreground count is $F_M=\sum_{j=1}^{K}t_j$. For the sampled mask, the predicted foreground count $F_i$ and its intersection count $C_i$ with the target are:
\begin{equation}
    F_i=\sum_{j=1}^{K}\widehat M_{ij}n_j,
    \qquad
    C_i=\sum_{j=1}^{K}\widehat M_{ij}t_j.
\end{equation}
To evaluate either assignment at cell $j$, first remove its contribution from the sampled counts:
\begin{equation}
    F_{i,-j}=F_i-\widehat M_{ij}n_j,
    \qquad
    C_{i,-j}=C_i-\widehat M_{ij}t_j.
\end{equation}
Setting the cell to $a$ then adds $a n_j$ predicted foreground pixels and $a t_j$ intersection pixels. Substituting these counts into the smoothed Hard Dice in Eq.~(6) of the main paper gives:
\begin{equation}
    Q_{ij}(a)
    =
    \frac{2(C_{i,-j}+a t_j)+\varepsilon}
         {F_{i,-j}+a n_j+F_M+\varepsilon},
    \qquad a\in\{0,1\}.
    \label{eq:app-cspo-dice-counts}
\end{equation}
Equation~\eqref{eq:app-cspo-dice-counts} gives exactly the reward obtained by setting cell $j$ to $a$, applying $U$, and scoring the resulting mask. Evaluating it at $a=1$ and $a=0$ and taking the difference gives the signed flip reward difference $\Delta_{ij}$ in Eq.~(8) of the main paper. Every comparison uses counts from the original sampled mask, so flips do not accumulate across cells.

The cell counts can be accumulated in one pass over $\Omega$, with $\mathcal O(|\Omega|+K)$ preprocessing time. These counts depend only on the annotation and the action grid and can be reused across responses to the same input. For each sampled mask, computing $F_i$ and $C_i$ takes $\mathcal O(K)$ time, and evaluating Eq.~\eqref{eq:app-cspo-dice-counts} takes constant time per cell. All $K$ signed flip reward differences therefore require $\mathcal O(K)$ time per sampled mask after preprocessing, without materializing flipped masks or rerunning the segmentation network.

\section{Training Objectives and Rewards}
\label{app:training-objectives}

\subsection{Supervised Fine-Tuning}

Let $T_b^\star$ be the reference response for input $x_b=(I_b,Q_b)$, and let $\mathcal A_b$ denote its supervised assistant-token positions. The teacher-forced text loss is:
\begin{equation}
    \mathcal L_{\mathrm{CE}}
    =
    -\frac{\displaystyle\sum_b\sum_{t\in\mathcal A_b}
         \log\pi_\phi(T_{b,t}^\star\mid x_b,T_{b,<t}^\star)}
         {\displaystyle\sum_b|\mathcal A_b|}.
\end{equation}
Prompt and padding positions are excluded.

For one example, let $s_u$ be the final foreground probability at pixel $u$ on the target grid $\Omega$, and let $M_u$ be its binary label. Define $\ell_{\mathrm{BCE}}(s,m)=-m\log s-(1-m)\log(1-s)$. The final-mask terms in Eq.~(11) of the main paper are:
\begin{align}
    \mathcal L_{\mathrm{BCE}}
    &=\frac{1}{|\Omega|}\sum_{u\in\Omega}
      \ell_{\mathrm{BCE}}(s_u,M_u),\\
    \mathcal L_{\mathrm{Dice}}
    &=1-\frac{2\sum_{u\in\Omega}s_uM_u+\varepsilon}
              {\sum_{u\in\Omega}s_u+\sum_{u\in\Omega}M_u+\varepsilon},
\end{align}
where $\varepsilon=10^{-6}$. When the decoder produces multiple candidate masks, we supervise the candidate with the lowest sum of the two losses.

For coarse-mask supervision, we obtain $M_c$ by adaptive max pooling of $M$ to the resolution of $Z_c$. Let $\Omega_c$ denote this grid, $s_{c,u}=\sigma(Z_{c,u})$, $N_+=\sum_{u\in\Omega_c}M_{c,u}$, and $N_-=|\Omega_c|-N_+$. We compute the foreground weight separately for each target mask:
\begin{equation}
    w_+=\operatorname{clip}
         \!\left(\frac{N_-}{\max(N_+,1)},1,20\right).
\end{equation}
The coarse-mask loss sums the following two terms:
\begin{align}
    \mathcal L_{\mathrm{balanced\text{-}BCE}}
    &=\frac{1}{|\Omega_c|}\sum_{u\in\Omega_c}
       w_u\,\ell_{\mathrm{BCE}}(s_{c,u},M_{c,u}),\\
    \mathcal L_{\mathrm{Tversky}}
    &=1-\frac{\mathrm{TP}+\varepsilon}   {\mathrm{TP}+0.3\,\mathrm{FP}+0.7\,\mathrm{FN}+\varepsilon}.
\end{align}
Here, $w_u=w_+$ at foreground locations and $w_u=1$ elsewhere. The soft counts $\mathrm{TP}$, $\mathrm{FP}$, and $\mathrm{FN}$ are the sums over $\Omega_c$ of $s_{c,u}M_{c,u}$, $s_{c,u}(1-M_{c,u})$, and $(1-s_{c,u})M_{c,u}$, respectively. The mask losses are averaged over examples. Equation~(12) of the main paper combines text, final-mask, and coarse-mask supervision with weights $(0.1,1.0,0.3)$, respectively.

\subsection{Rollout Validity and Text Rewards}
\label{app:rollout-rewards}

For input $x_b$, let $T_{bi}$ be the $i$-th of $G=4$ sampled responses, and let $v_{bi}\in\{0,1\}$ indicate whether it passes the format check. The completion must contain exactly one literal \texttt{<seg>} marker, located inside the answer block, and exactly one occurrence of the corresponding segmentation token ID. Its final token must be a tokenizer EOS or PAD token accepted by the parser. Validity does not depend on matching the ground-truth class name.

For each valid response, we sample one Bernoulli mask $\widehat M_{bi}$ and score it using the smoothed Hard Dice in Eq.~(6) of the main paper. The format check gates the scalar reward passed to the text optimizer:
\begin{equation}
    r_{bi}=
    \begin{cases}
      R(\widehat M_{bi},M_b), & v_{bi}=1,\\
      -1,                    & v_{bi}=0.
    \end{cases}
    \label{eq:app-text-reward}
\end{equation}
There is no separate bonus for satisfying the format. Invalid responses, including completions that reach the length cap without a recognized terminal token, remain in the text rollout group.

\subsection{Group-Relative Text Policy Optimization}

We use GRPO with the token-level loss normalization of DAPO. For each input $x_b$, we center the rewards over its $G$ responses:
\begin{equation}
    \bar r_b=\frac{1}{G}\sum_{i=1}^{G}r_{bi},
    \qquad
    A_{bi}=\operatorname{sg}(r_{bi}-\bar r_b),
    \label{eq:app-grpo-advantage}
\end{equation}
where $\operatorname{sg}$ denotes stop-gradient. We do not divide by the reward standard deviation. Every completion token of $T_{bi}$ receives the same response-level advantage $A_{bi}$.

Let $\bar\pi_\phi$ denote the policy used for token scoring and let $s_{bit}(\phi)=\log\bar\pi_\phi(T_{bi,t}\mid x_b,T_{bi,<t})$. The token probability ratio and its clipped counterpart are:
\begin{align}
    \rho_{bit}(\phi)
    &=\exp\!\bigl(s_{bit}(\phi)
      -\operatorname{sg}(s_{bit}(\phi_{\mathrm{old}}))\bigr),\\
    \bar\rho_{bit}(\phi)
    &=\operatorname{clip}\!\left(\rho_{bit}(\phi),0.8,1.2\right).
\end{align}
Token scoring uses temperature-scaled logits. The rollout sampler also applies nucleus sampling and a generation-time bias for \texttt{<seg>}; neither is applied when computing the ratio. Here, $\phi_{\mathrm{old}}$ denotes the text parameters at rollout time. With one optimizer update per rollout batch and unchanged parameters before that update, the old log probability can be computed as a detached copy of the current log probability. The ratio then has forward value one, while its numerator still carries a gradient.

The clipped contribution of token $t$ is:
\begin{equation}
    g_{bit}(\phi)=
      \min\!\bigl\{\rho_{bit}(\phi)A_{bi},\,
                  \bar\rho_{bit}(\phi)A_{bi}\bigr\}.
\end{equation}
Let $B$ be the number of input groups in the optimizer update and let $L_{bi}$ be the number of generated tokens included in the loss for $T_{bi}$. The text objective is:
\begin{equation}
\begin{aligned}
    \mathcal L_{\mathrm{GRPO}}(\phi)
    &=-\frac{1}{N_{\mathrm{tok}}}
      \sum_{b=1}^{B}\sum_{i=1}^{G}\sum_{t=1}^{L_{bi}}
      g_{bit}(\phi),\\
    N_{\mathrm{tok}}
    &=\sum_{b=1}^{B}\sum_{i=1}^{G}L_{bi}.
\end{aligned}
\label{eq:app-grpo-loss}
\end{equation}
The denominator counts completion tokens across the entire update batch rather than normalizing each response separately. It excludes padding added for batching and includes the generated tokens of invalid or truncated responses. Following DAPO, we omit the reference-policy KL term. We retain symmetric clipping and do not use dynamic resampling or length-dependent reward shaping.

\subsection{Gradient Paths During Reinforcement Learning}

The two branches use the same rollouts. For valid responses, the sampled mask provides both the scalar reward for GRPO and the counterfactual reward differences for CSPO. The text branch treats the mask reward as a constant and updates only $\phi$. The spatial branch detaches the contextual language representations and the counterfactual differences. Its gradient passes through the Bernoulli probabilities to AffiConn and the mask decoder, with zero contribution from invalid responses. Under these stop-gradient conventions, Eq.~(14) of the main paper gives:
\begin{equation}
    \nabla_\phi\mathcal L_{\mathrm{RL}}
    =\nabla_\phi\mathcal L_{\mathrm{GRPO}},
    \qquad
    \nabla_\theta\mathcal L_{\mathrm{RL}}
    =\nabla_\theta\mathcal L_{\mathrm{CSPO}}.
\end{equation}
The reinforcement learning stage does not include supervised losses.

\section{Construction of ComLesion++-24K}
\label{app:comlesion-construction}

\begin{figure*}[t]
    \centering
    \includegraphics[width=0.9\textwidth]{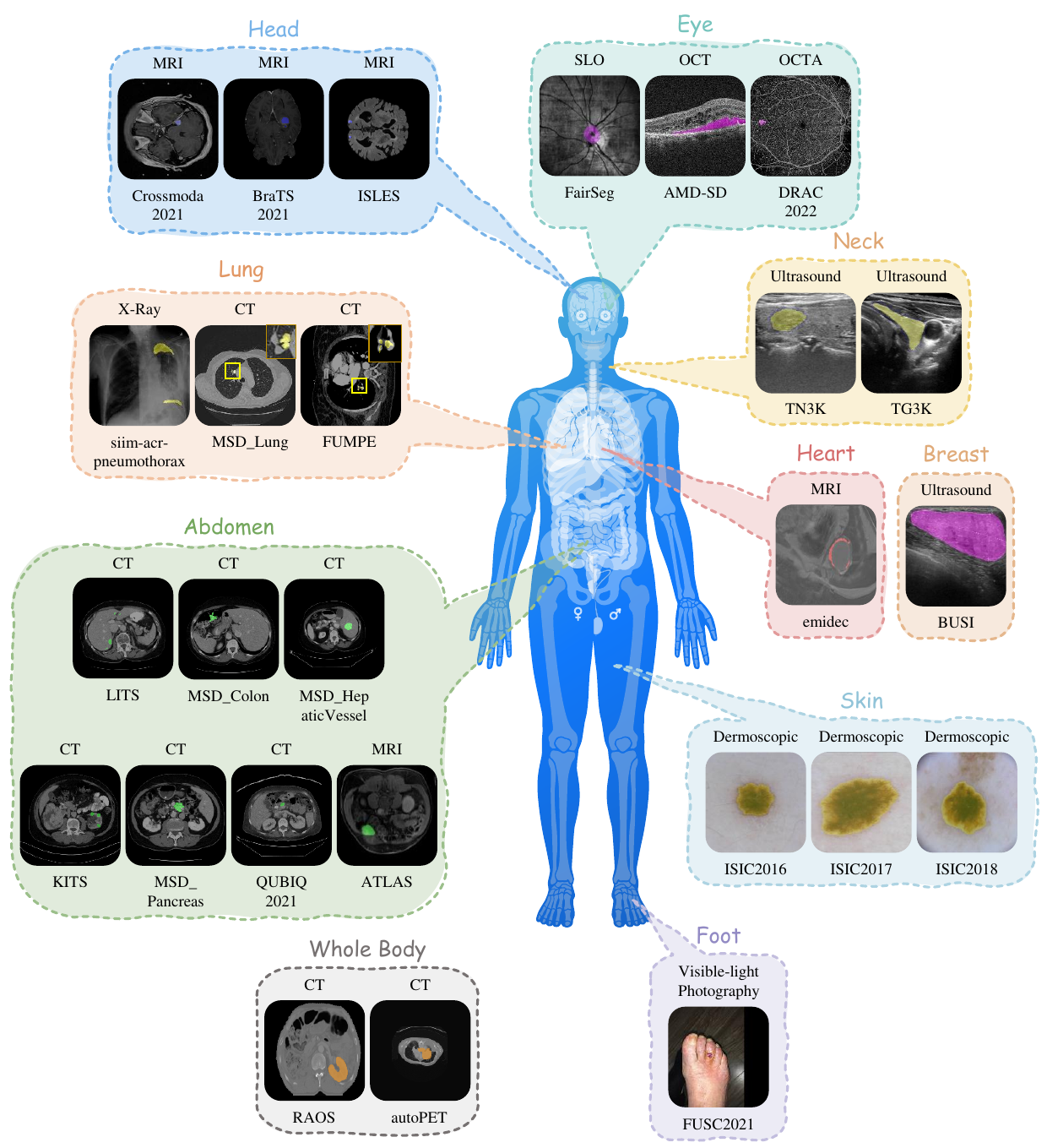}
    \caption{Anatomical overview of ComLesion++. Representative images are grouped by anatomical region and labeled with their imaging modalities and source datasets. Segmentation targets are highlighted on the images.}
    \label{fig:comlesionpp_anatomical_overview}
\end{figure*}\textbf{}

\begin{figure*}[htbp]
    \centering
    \begin{subfigure}[b]{0.33\linewidth}
        \centering
        \includegraphics[width=\linewidth]{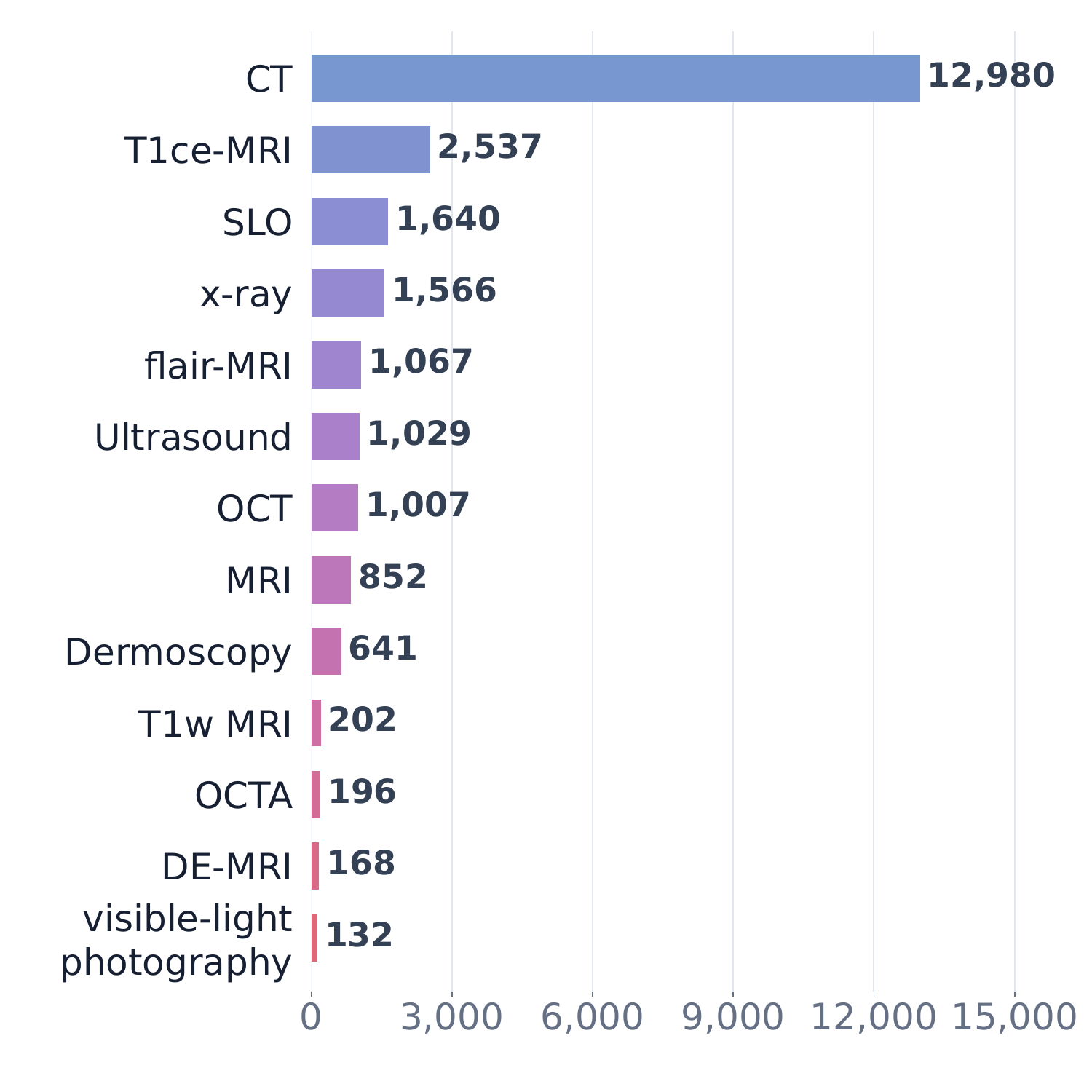}
        \caption{Imaging modalities}
        \label{fig:app-comlesion-modality}
    \end{subfigure}\hfill
    \begin{subfigure}[b]{0.33\linewidth}
        \centering
        \includegraphics[width=\linewidth]{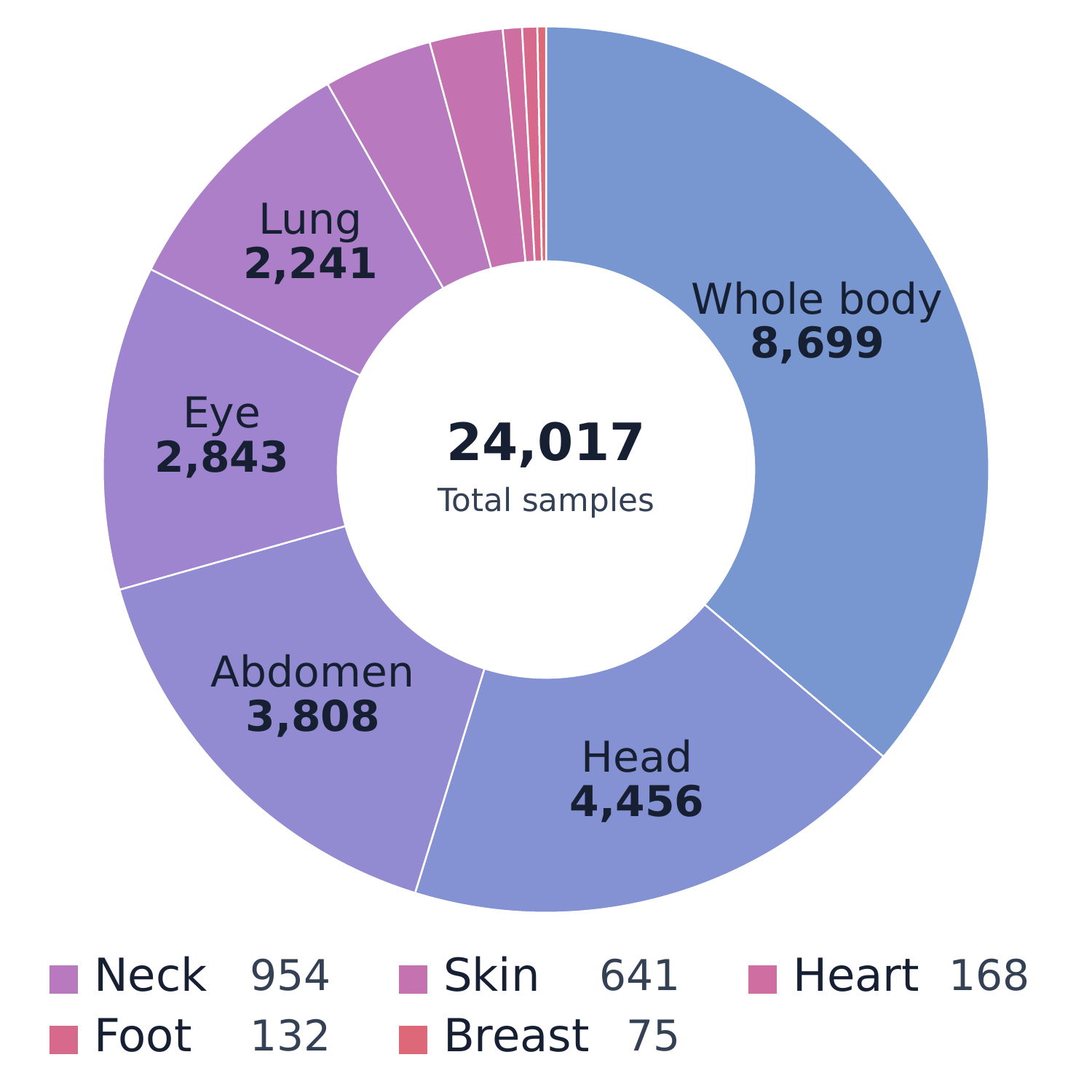}
        \caption{Anatomical groups}
        \label{fig:app-comlesion-anatomy}
    \end{subfigure}\hfill
    \begin{subfigure}[b]{0.33\linewidth}
        \centering
        \includegraphics[width=\linewidth]{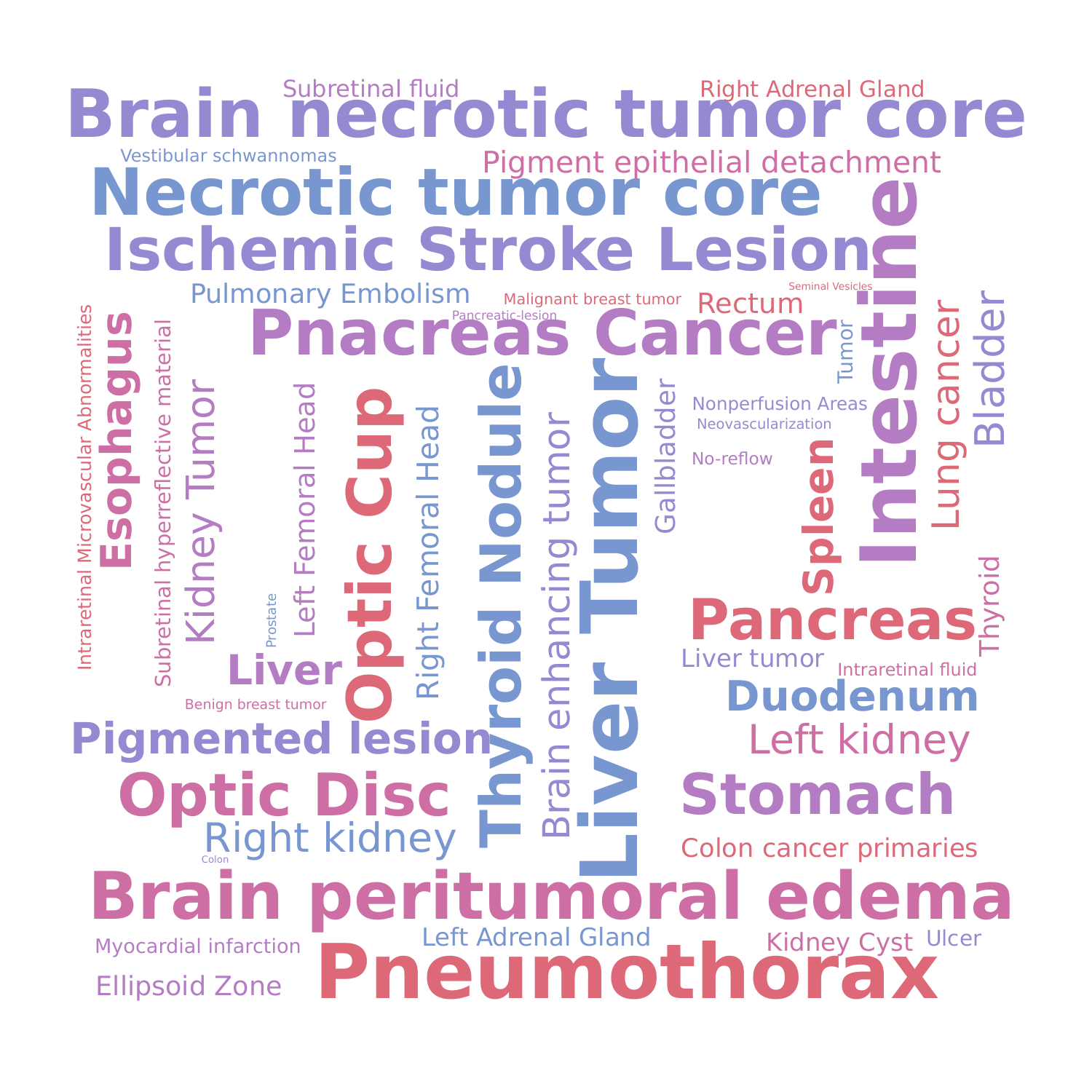}
        \caption{Target labels}
        \label{fig:app-comlesion-targets}
    \end{subfigure}\hfill
    \caption{Composition of ComLesion++-24K across both splits.
    Left: record counts by imaging modality or sequence label.
    Center: record counts by anatomical reporting group.
    Right: a frequency-based word cloud of target labels, including
    lesions and anatomical structures.}
    \label{fig:app-comlesion-composition}
\end{figure*}

\subsection{Source Datasets and Candidate Records}
We extend ComLesion-14K with samples from three public datasets. RAOS contributes CT images for organ segmentation, including scans from a collection that covers postoperative anatomy. FairSeg contributes scanning laser ophthalmoscopy (SLO) fundus images with optic disc and optic cup masks. From autoPET, we use CT images with tumor masks from the paired FDG-PET/CT collection. Each candidate is a 2D image or slice paired with a binary mask for one target label. Figure~\ref{fig:comlesionpp_anatomical_overview} shows representative examples from the three added sources alongside examples from the inherited release.

\subsection{Difficulty Scoring}
Following the difficulty-aware curation strategy of ComLesion-14K, we use the errors of conventional segmentation models to rank candidates. For each source and target label, the scoring pipeline fits label-specific binary segmenters on up to 500 randomly selected examples and scores the full candidate pool for that label. We use U-Net++, Swin-Unet, and TransUNet. Only candidates with a Dice score from all three models are eligible for filtering. For candidate $s$, let $D_m(s)$ be the Dice of the thresholded prediction from model $m$. Its difficulty is:
\begin{equation}
    d(s)=1-\frac{1}{3}\sum_{m=1}^{3}D_m(s).
    \label{eq:app-comlesion-difficulty}
\end{equation}
Larger values indicate lower mean overlap. These scores are used for curation before the downstream train/test split; they are not held-out performance estimates for the scoring models.

\paragraph{Stage 1: Clauset-style tail fitting.}
We fit a continuous power-law tail separately for each source and target label. For each candidate cutoff $a>0$, let $\mathcal T_a=\{s:d(s)\geq a\}$ and $n_a=|\mathcal T_a|$. We consider observed positive difficulty values that leave at least 30 candidates in the tail. If more than 200 cutoffs are eligible, we evaluate up to 200 cutoffs at evenly spaced ranks. The maximum-likelihood estimate of the exponent is:
\begin{equation}
    \widehat{\alpha}(a)
    =1+\frac{n_a}{\sum_{s\in\mathcal T_a}\log(d(s)/a)}.
\end{equation}
For cutoffs with a finite estimate, we compare the fitted CDF $1-(d/a)^{1-\widehat{\alpha}(a)}$ with the empirical tail CDF at the sorted tail observations. We select the cutoff with the smallest maximum absolute discrepancy and retain candidates at or above it. The fitted tail provides an adaptive screening threshold for each group.

\paragraph{Stage 2: Knee selection within the tail.}
We sort the retained candidates from highest to lowest difficulty and normalize both rank and difficulty to the unit scale. On this empirical rank--difficulty curve, we use a geometric rule inspired by Kneedle: we join the two endpoints with a straight line and take the point with the largest perpendicular distance to that line as the knee. We retain the prefix from the highest-difficulty candidate through the knee, inclusive. Both stages operate independently for each source and target label. Table~\ref{tab:app-comlesion-construction} reports the number of records retained at each stage.

\subsection{Instruction Records and Split Construction}
For each retained image--mask pair, we instantiate a segmentation query from templates using the modality, anatomy, and target name. The binary mask is retained as pixel-level supervision, and bounding boxes are derived from its connected components. For the added records, we generate reference rationales with GPT-5.5, conditioned on the image, its reference mask, and the source metadata. The prompt requests two paragraphs: one describing the anatomy and target appearance, and one explaining the visual cues for locating and separating the target. It instructs the model to use the mask to locate the target without mentioning the annotation in the rationale.

We split the selected records separately within each source by their case or volume identifiers. A seeded greedy assignment targets a 5:1 train-to-test ratio by record count while keeping each source--case group intact. No such group occurs in both partitions among the added records. We preserve the original ComLesion-14K split and append the new records to their corresponding partitions. This adds 8,596 training and 1,743 test records, yielding 19,853 training and 4,164 test records in total.

\begin{table}[t]
    \centering
    \caption{Construction of ComLesion++-24K. The scoring and
    tail-fitting columns apply to the three added sources. Counts
    refer to image--target records, rather than patients or volumes.}
    \label{tab:app-comlesion-construction}
    \scriptsize
    \setlength{\tabcolsep}{5pt}
    \begin{tabular*}{\columnwidth}{lrrrrr}
        \toprule
        Source & Scored & After tail fit & Train & Test & Final total \\
        \midrule
        RAOS     & 84,309 & 33,004 & 7,135 & 1,449 & 8,584 \\
        FairSeg  & 20,000 & 7,024  & 1,366 & 274   & 1,640 \\
        autoPET  & 20,211 & 331    & 95    & 20    & 115 \\
        \midrule
        Added records  & 124,520 & 40,359 & 8,596  & 1,743 & 10,339 \\
        ComLesion-14K  & --      & --     & 11,257 & 2,421 & 13,678 \\
        \midrule
        ComLesion++-24K & --     & --     & 19,853 & 4,164 & 24,017 \\
        \bottomrule
    \end{tabular*}
\end{table}

\subsection{Dataset Composition}
The 24,017 records represent 26 named source datasets: 23 in the inherited release and three added here. The combined dataset contains 54 target labels as recorded in the metadata, covering both lesions and anatomical structures. The training split contains all 54 labels, and the test split contains 53. All nine samples labeled \texttt{Seminal Vesicles} are in the training split. Figure~\ref{fig:app-comlesion-composition} shows the distributions of imaging modalities \subref{fig:app-comlesion-modality}, anatomical groups \subref{fig:app-comlesion-anatomy}, and target labels \subref{fig:app-comlesion-targets} across the training and test sets. The modality panel reports 13 imaging labels, counting MRI sequence labels separately; CT is the largest group with 12,980 records. For the anatomical panel, we normalize capitalization yielding ten reporting groups.

\subsection{Prompts for Reference Rationale Generation}
\label{app:cot-prompts}

We use the following prompts to generate reference rationales for the added samples. Fields in braces are filled with sample metadata. The user message is followed by the original image and its binary target mask, in that order.

\paragraph{System prompt.}
\begin{Verbatim}
You are an expert medical imaging analyst.

You will be provided with:

- A medical image.
- A binary segmentation mask indicating the target structure.
- Metadata:

  Modality: {modality}
  Anatomical Context: {anatomy}
  Target Structure Category: {target_type}
  Target Structure: {class_name}

The target structure may be an organ, anatomical structure, lesion, tumor, nodule, or other clinically relevant region.

The segmentation mask indicates the exact target region. Use it only to identify the target location and extent. All descriptions and reasoning must remain grounded in the visual appearance of the image.

Your task is to generate a concise medical segmentation rationale consisting of two paragraphs.

Step 1: Anatomical and Target Perception

Describe the overall anatomical context expected in a typical {modality} image of the {anatomy}. Then describe the target structure, namely {class_name}, as it appears in the image, including anatomical location, spatial relationship to surrounding structures, shape and morphology, boundary characteristics, intensity / echogenicity / signal appearance, internal texture or heterogeneity, and visually distinctive features. This paragraph should simulate the initial visual assessment performed by an experienced clinician.

Step 2: Segmentation-Oriented Localization Reasoning

Explain how the target structure can be accurately localized and separated from surrounding tissues. Use observations from Step 1 as evidence. Explain foreground-background differences, boundary-defining visual cues, challenging or ambiguous borders if present, and how nearby anatomical structures can be distinguished from the target structure. Focus on visual localization rather than diagnosis.

Requirements:

- Write in fluent medical English.
- Use exactly two paragraphs.
- Paragraph 1 corresponds to Step 1.
- Paragraph 2 corresponds to Step 2.
- Do not mention masks, annotations, contours, labels, segmentation maps, ground-truth information, or the fact that two images were provided.
- Do not refer to yourself.
- Do not output lists or bullet points.
- Keep the total length between 100 and 150 words.
- Return valid JSON only, with exactly these keys:
  {"step1": "...", "step2": "...", "cot": "step1 paragraph\n\nstep2 paragraph"}
\end{Verbatim}

\paragraph{User prompt.}
\begin{Verbatim}
Generate a segmentation-oriented medical rationale for this sample.

Metadata:
- Dataset: {dataset}
- Modality: {modality}
- Anatomical Context: {anatomy}
- Target Structure Category: {target_type}
- Target Structure: {class_name}
- Label ID: {label}
- Volume ID: {volume_id}
- Image Name: {image_name}

Input images:
- Image 1: the original medical image.
- Image 2: a binary mask that identifies the target structure. Use it only to locate the target region; do not mention it in the output.
\end{Verbatim}

\section{Baseline Evaluation Protocol}
\label{app:baseline-evaluation}

\paragraph{Evaluation data and scoring.}
We evaluate the baselines in Table~1 of the main paper on all 4,164 test samples of ComLesion++-24K and all 2,480 samples in the official U-MRG-14K test split. Language-conditioned methods use the dataset question and their method-specific prompt. The four conventional segmentation models take the image as input.

For each sample, we compute Hard Dice and IoU between the binary prediction and the target on the evaluation grid of the corresponding method. For nonempty unions, the two scores are:
\begin{equation}
    \mathrm{Dice}_i=\frac{2|\widehat M_i\cap M_i|}
                          {|\widehat M_i|+|M_i|},
    \qquad
    \mathrm{IoU}_i=\frac{|\widehat M_i\cap M_i|}
                         {|\widehat M_i\cup M_i|}.
\end{equation}
When both binary masks are empty, the mask scorer assigns both overlaps a value of one. A sample is counted toward \textit{Fail} when both reported scores are zero. We average the scores over the full test split.

\subsection{Conventional Segmentation Models}

We train U-Net++, TransUNet, Swin-Unet, and nnU-Net separately on the training split of each benchmark. The training split is partitioned into optimization and validation subsets with a 10\% validation target, stratified by source and target category. U-Net++, the hybrid CNN--Transformer TransUNet, and the Swin-T encoder with a symmetric U-Net decoder are trained from scratch under a common recipe. Images and targets are padded to a square and resized to $256\times256$, using bilinear interpolation for images and nearest-neighbor interpolation for masks. Training uses random horizontal and vertical flips and rotations in multiples of $90^\circ$.

The three models are optimized for 200 epochs with a batch size of 8, AdamW, an initial learning rate of $10^{-4}$, weight decay of $10^{-4}$, and cosine learning-rate decay. The training loss is the sum of BCE and Soft Dice losses. We evaluate the checkpoint with the highest validation Dice. At test time, logits are bilinearly restored to the padded image size, cropped back to the original image extent, and binarized at a foreground probability of 0.5.

For nnU-Net, we use the nnU-Net v2 planner and preprocessor, the 2D full-resolution configuration, and fold 0 constructed from the same optimization and validation indices. We use the default \texttt{nnUNetTrainer} schedule and evaluate its final fold-0 checkpoint.

\subsection{Box-Prompted General and Medical-Specific Models}

Each checkpoint in Table~\ref{tab:app-box-baselines} receives the dataset question with a localization instruction that specifies the expected output format and coordinate convention. The vision-capable checkpoints also receive the test image through their respective image processors. HuatuoGPT-o1-8B is text-only: its box prediction is conditioned on the question and original image dimensions, and the image is provided to MedSAM2. All checkpoints in this group use greedy generation and are evaluated as released.

\begin{table*}[t]
    \centering
    \scriptsize
    \setlength{\tabcolsep}{4pt}
    \caption{Checkpoints and grounding conventions for the shared box-to-MedSAM2 evaluation. XYXY lists the two corners in $(x,y)$ order; YXYX lists them in $(y,x)$ order. The token column gives the maximum number of new tokens.}
    \label{tab:app-box-baselines}
    \begin{tabular*}{\textwidth}{lllr}
        \toprule
        Method & Checkpoint & Requested output coordinates & Tokens \\
        \midrule
        Qwen3-VL-4B
        & \texttt{Qwen/Qwen3-VL-4B-Instruct}
        & JSON \texttt{bbox\_2d}, XYXY in $[0,1000]$ & 256 \\
        Qwen3-VL-8B
        & \texttt{Qwen/Qwen3-VL-8B-Instruct}
        & Same Qwen grounding format & 256 \\
        Qwen3-VL-30B-A3B
        & \texttt{Qwen/Qwen3-VL-30B-A3B-Instruct}
        & Same Qwen grounding format & 256 \\
        Qwen3.8-27B
        & \texttt{Qwen/Qwen3.8-27B}
        & Same Qwen grounding format & 256 \\
        InternVL3.5-8B
        & \texttt{OpenGVLab/InternVL3\_5-8B}
        & \texttt{<ref>} prompt; bracketed XYXY in $[0,1000]$ & 256 \\
        GLM-4.6V-Flash
        & \texttt{zai-org/GLM-4.6V-Flash}
        & Native grounding markers; XYXY in $[0,1000]$ & 256 \\
        Kimi-VL-A3B
        & \texttt{moonshotai/Kimi-VL-A3B-Instruct}
        & JSON \texttt{bbox\_2d}, XYXY in $[0,1]$ & 256 \\
        \midrule
        MedGemma-1.5-4B
        & \texttt{google/medgemma-1.5-4b-it}
        & JSON \texttt{box\_2d}, YXYX in $[0,1000]$ on a padded square
        & 1,000 \\
        Lingshu-7B
        & \texttt{lingshu-medical-mllm/Lingshu-7B}
        & JSON \texttt{bbox\_2d}, XYXY in $[0,1000]$ & 256 \\
        HuatuoGPT-o1-8B
        & \texttt{FreedomIntelligence/HuatuoGPT-o1-8B}
        & \texttt{<box>} tags in original image pixels, parsed
          from the final-response section & 2,048 \\
        \bottomrule
    \end{tabular*}
\end{table*}

\paragraph{Prompting and output parsing.}
The Qwen and Lingshu instructions request one JSON box for each disconnected target region. InternVL uses the referring expression inside \texttt{<ref>} tags and its dynamic image tiling pipeline. GLM uses its native pinpointing instruction and box markers; Kimi uses a JSON list of normalized \texttt{bbox\_2d} entries. Thinking is disabled in the chat templates for Qwen3.8 and GLM. The MedGemma adapter pads the image to a centered square and parses the \texttt{box\_2d} predictions from the final response. The HuatuoGPT adapter parses pixel-coordinate boxes from the \texttt{Final Response} section.

For an image of width $W$ and height $H$, a coordinate pair $(x,y)$ normalized to $[0,S]$ is mapped to $(Wx/S,Hy/S)$, where $S=1000$ or $S=1$ as specified in the table. For MedGemma, we first convert YXYX to XYXY, scale both axes by the side length of the padded square divided by 1000, and subtract the left and top padding offsets. The resulting boxes are clipped to the original image extent, and boxes with nonfinite coordinates or zero area are discarded. The evaluator retains at most 32 usable boxes per response.

Response format and box usability are tracked separately. For example, a geometrically valid box recovered from text surrounding a JSON list can still prompt MedSAM2. A response from which no usable box is recovered produces an empty prediction.

\paragraph{Shared box-to-mask conversion.}
All boxes from Table~\ref{tab:app-box-baselines} are passed to the same MedSAM2 checkpoint, \texttt{MedSAM2\_latest.pt}, with the SAM 2.1 Hiera-T configuration at an input size of $512\times512$. MedSAM2 encodes the original RGB image and uses each recovered box as a geometric prompt. With multimask output enabled, we select the candidate with the highest decoder-predicted IoU for each box. We threshold the mask logits at zero and take the union of the selected masks in the original image grid:
\begin{equation}
    k_j^\star=\arg\max_k \widehat q_{jk},
    \qquad
    \widehat M=\bigcup_{j=1}^{J}
       \{u:z_{j k_j^\star}(u)>0\},
\end{equation}
where $J$ is the number of usable boxes, $\widehat q_{jk}$ is the decoder's quality score for candidate $k$ of box $j$, and $z_{jk}(u)$ is its mask logit at image pixel $u$. The union preserves separate predicted regions when a response contains more than one box.

\subsection{Grounding-Specific Segmentation Methods}

Table~\ref{tab:app-specialized-baselines} distinguishes the released or author-provided checkpoints from the models trained on the target benchmark. For the four local adaptations, we initialize Qwen3-VL-8B-Instruct and MedSAM2 separately for each benchmark and retain each method's text-to-mask interface. 

\begin{table*}[t]
    \centering
    \caption{Grounding-specific baselines in Table~1 of the main paper. The dagger marks adaptations trained separately on the corresponding benchmark. The token column gives the maximum number of new tokens at test time.}
    \label{tab:app-specialized-baselines}

    \scriptsize
    \setlength{\tabcolsep}{4pt}
    \begin{tabular*}{\textwidth}{p{0.10\linewidth}p{0.40\linewidth}p{0.35\linewidth}r}
        \toprule
        Method & Evaluated checkpoint or training schedule
               & Input to the mask decoder & Tokens \\
        \midrule
        Seg-Zero-7B
        & \texttt{Ricky06662/Seg-Zero-7B}
        & One predicted box and two positive points;
          SAM2 Hiera-Large & 1,024 \\
        MedReasoner-7B
        & \texttt{zzzyzh/MedReasoner-Soft-7B}
        & One predicted box and two positive points;
          MedSAM2 & 2,048 \\
        CORE-Seg (3B)
        & Author-provided checkpoint;
          Qwen2.5-VL-3B-Instruct base
        & Last generated \texttt{<seg>} state through the
          residual connector and attention pooling & 768 \\
        \midrule
        LISA$^\dagger$
        & 5,000 updates, including 100 warmup updates;
          final checkpoint
        & One projected \texttt{[SEG]} state & 64 \\
        MediSee$^\dagger$
        & 5,000 updates, including 100 warmup updates;
          final checkpoint
        & Fused \texttt{[SEG]} and \texttt{[BBOX]} states;
          semantic prompt and regressed box & 64 \\
        MedPLIB$^\dagger$
        & Three epochs for the vision-language expert,
          ten for the grounding expert, and three for the
          fused model; final stage-IV checkpoint
        & First generated \texttt{<seg>} state through the
          text projector & 96 \\
        LENS$^\dagger$
        & One mask-alignment epoch followed by one joint RL
          and mask-supervision epoch; final checkpoint
        & 64 continuous queries mapped to a sparse mask prompt
        & 256 \\
        \bottomrule
    \end{tabular*}
\end{table*}

\paragraph{Released and author-provided checkpoints.}
Seg-Zero uses its original single-target grounding prompt on an $840\times840$ input. Its parser maps the generated coordinates back to the original image before passing the box and two points to SAM2 Hiera-Large. MedReasoner uses its batch-evaluation prompt with reasoning enabled and its native box-and-point parser. Its geometric prompts are passed to MedSAM2. Both methods select the mask with the highest predicted quality score. CORE-Seg uses its original reasoning prompt and decodes the mask from the last generated \texttt{<seg>} state. A response without that token produces an empty mask.

\paragraph{Locally trained adaptations.}
LISA and MediSee use short supervised answers without a reasoning trace. LISA optimizes text CE plus $2\mathcal L_{\mathrm{BCE}}+0.5\mathcal L_{\mathrm{Dice}}$. Its evaluator requires one \texttt{[SEG]} token. MediSee adds a box regression term with weight 2 to the same CE and mask losses. Its evaluator requires one \texttt{[SEG]} followed by one \texttt{[BBOX]}. Gated fusion of the two hidden states feeds a semantic prompt head and a box regression head, whose outputs jointly condition MedSAM2.

MedPLIB uses direct answers within an \texttt{<answer>} block. The vision-language expert is trained with CE, and the grounding expert is trained with CE plus BCE and five times the Dice loss. The fused stage uses two experts with top-1 routing and optimizes CE plus twice the BCE loss and half the Dice loss. At test time, the evaluator uses the first \texttt{<seg>} token in a valid answer when multiple such tokens are generated. Invalid answers receive zero overlap scores. LISA, MediSee, and MedPLIB score masks on the $512\times512$ target grid used by their evaluators.

LENS first trains its continuous query and mask pathway with the text backbone frozen and reference box text supplied as context. In the joint stage, it samples four responses per question and combines a reasoning-format reward with squared box IoU and squared mask IoU, alongside BCE and Dice supervision. At test time, the 64 learned queries are appended after the generated response and mapped to a sparse prompt. The parsed text box is recorded as a localization prediction; the mask is decoded from the learned prompt and resized to the original image grid.

\section{Implementation Details}
\label{app:implementation-details}

\paragraph{Backbones and trainable parameters.}
The 3B and 8B variants use Qwen2.5-VL-3B-Instruct and Qwen3-VL-8B-Instruct, respectively. Both initialize the segmentation branch from the same MedSAM2 checkpoint (\texttt{MedSAM2\_latest.pt}, SAM 2.1 Hiera-T). The Qwen branch uses its native image processor, while the MedSAM2 branch receives RGB images resized to $512\times512$ and normalized with ImageNet statistics. Target masks are resized to the same grid using nearest-neighbor interpolation. We keep the MedSAM2 image and prompt encoders, the IoU prediction head, and the objectness head and token frozen. The trainable parameters are the Qwen LoRA adapters, the token-specific input and output parameters for \texttt{<answer>} and \texttt{<seg>}, AffiConn, and the remaining mask decoder parameters. LoRA is applied to the query, key, value, and output projections of attention, with rank 16, scaling parameter 32, and dropout 0.05 during SFT. Dropout is disabled during RL.

\paragraph{AffiConn dimensions.}
We extract the final-layer state of \texttt{<seg>} and the answer token states preceding it within the answer block. A shared layer normalization and linear projection map these states from width 2,048 (3B) or 4,096 (8B) to width 256. Four learnable 256-dimensional prompt queries interact with the projected states through two two-way attention blocks. Each block uses eight attention heads and a feed-forward width of 512. The sparse branch produces four 256-dimensional MedSAM2 prompt embeddings.

The dense branch operates on the $32\times32$ MedSAM2 image embedding, with 256 channels. It uses two affinity gating blocks with a matching dimension of 64. The convolutional mixer in each block expands the channels from 256 to 512 with a $3\times3$ convolution and projects them back to 256 with a $1\times1$ convolution. The coarse head predicts one logit per location on the $32\times32$ grid. We bilinearly resize the sigmoid probabilities to $128\times128$, the input size of the MedSAM2 mask prompt encoder. The encoded coarse prompt and the learned dense residual are added on the $32\times32$ embedding grid.

\paragraph{Supervised fine-tuning.}
We optimize Eq.~(12) with $(\lambda_{\mathrm{text}},\lambda_{\mathrm{mask}},
\lambda_{\mathrm{coarse}})=(0.1,1.0,0.3)$. The reference response contains an answer block and one \texttt{<seg>} token. The SFT batch size is 32 image--query pairs per optimizer update. We use AdamW with constant learning rates as listed in Table~\ref{tab:app-affirms-training-lr}.

\begin{table}[t]
    \centering
    \caption{Learning rates for AFFIRM-Seg. RL values are the base learning rates before scheduling.}
    \label{tab:app-affirms-training-lr}
    \scriptsize
    \setlength{\tabcolsep}{4pt}
    \begin{tabularx}{\linewidth}{>{\raggedright\arraybackslash}Xcc}
        \toprule
        Parameter group & SFT & RL \\
        \midrule
        Qwen attention LoRA & $2\times10^{-5}$ & $10^{-6}$ \\
        Token-specific parameters & $2\times10^{-4}$ & $10^{-6}$ \\
        AffiConn & $10^{-4}$ & $10^{-5}$ \\
        MedSAM2 mask decoder & $10^{-5}$ & $10^{-5}$ \\
        \bottomrule
    \end{tabularx}
\end{table}

\paragraph{Reinforcement learning and action grid.}
RL starts from the final SFT checkpoint and runs for one epoch. We sample $G=4$ responses per query using temperature 0.7, top-$p$ 0.9, and an additive generation logit bias of 0.5 for \texttt{<seg>}. A full rollout batch contains 16 responses from four queries and is used for one optimizer update. The text branch uses the group-centered GRPO objective described in the training objectives appendix. AdamW uses a warmup over the first 5\% of updates followed by linear decay. Both stages use BF16 mixed precision, seed 42, and gradient norm clipping at 1.0. Weight decay is 0.01, with zero decay for the token-specific parameter group during SFT.

For each valid response, the selected decoder logits are bilinearly resized to a $64\times64$ action grid before the sigmoid. We draw one binary mask by sampling the 4,096 Bernoulli actions. The sampled mask is then resized to the $512\times512$ target grid using nearest-neighbor interpolation for Hard Dice scoring. The $32\times32$ coarse prompt remains continuous throughout RL; the Bernoulli actions are defined on the final decoder prediction.

\paragraph{Inference and mask evaluation.}
We generate responses greedily from the image and query, without a reference response or a generation logit bias. The evaluator checks the response structure, termination, and presence of exactly one \texttt{<seg>} token in the answer. For valid responses, we encode the generated sequence and pass its contextual states through AffiConn. We select the mask candidate with the highest decoder-predicted IoU.

We bilinearly resize the selected decoder logits to the $512\times512$ evaluation grid and assign a pixel to the foreground when its sigmoid probability is strictly above 0.5. Inference uses deterministic masks at this resolution.

\section{More Experimental Details}
\label{app:more-experimental-details}

We break down the ComLesion++-24K results in Table~1 of the main paper by imaging modality and segmentation target. We use the saved predictions of AFFIRM-Seg at the end of supervised fine-tuning (SFT) and after reinforcement learning (RL) for both the 8B and 3B variants. All four checkpoints were evaluated on the same 4,164 test samples. We group these samples separately by imaging modality or sequence (13 groups) and by target label (53 of the 54 labels in the full dataset). For each group, we average the per-sample Dice scores and express the mean as a percentage. We compute the change after RL as the difference between the RL and SFT means for the same model size and group, in percentage points (pp). The overall Dice in Table~1 weights each group by its number of test samples.

\paragraph{Overall results.}
After RL, overall Dice increases from 40.28\% to 47.17\% for the 8B variant and from 37.98\% to 46.82\% for the 3B variant. The respective gains are 6.89 and 8.84 pp. The 3B variant shows a larger gain from its SFT checkpoint, and the overall difference between the two variants narrows from 2.30 pp after SFT to 0.35 pp after RL.

\paragraph{Results by imaging modality.}

\begin{figure}[t]
    \centering    
    \includegraphics[width=0.47\textwidth]{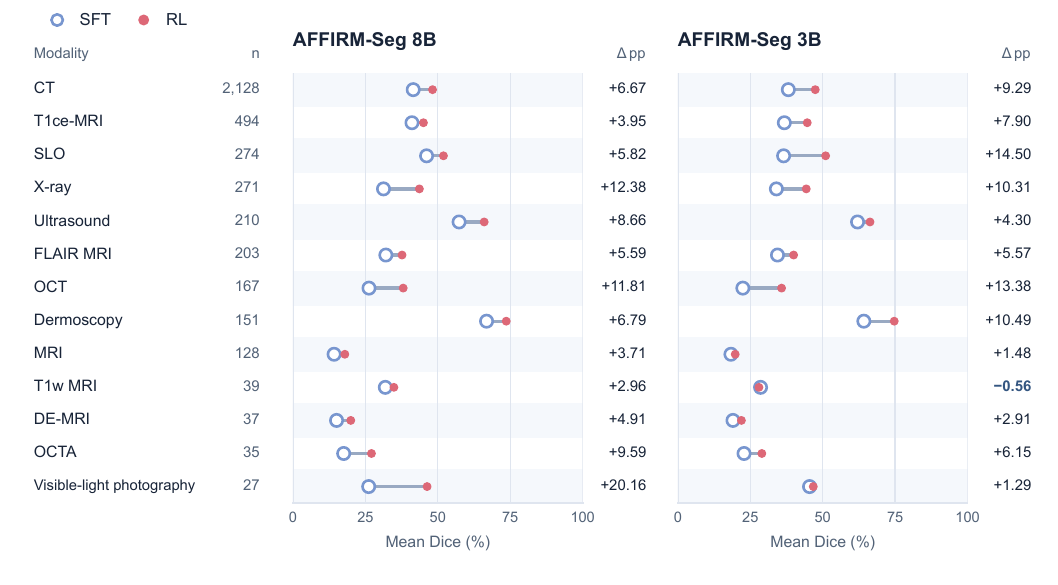}
    \caption{Mean Dice by imaging modality or sequence on the ComLesion++-24K test set. Open blue circles denote SFT checkpoints and filled pink circles denote RL checkpoints. The column to the right of each panel gives the signed change from SFT to RL in percentage points. Rows are ordered by the number of test samples \(n\).}
    \label{fig:app-dice-by-modality}
\end{figure}

\begin{figure*}[ht]
    \centering
    \includegraphics[width=0.9\textwidth]{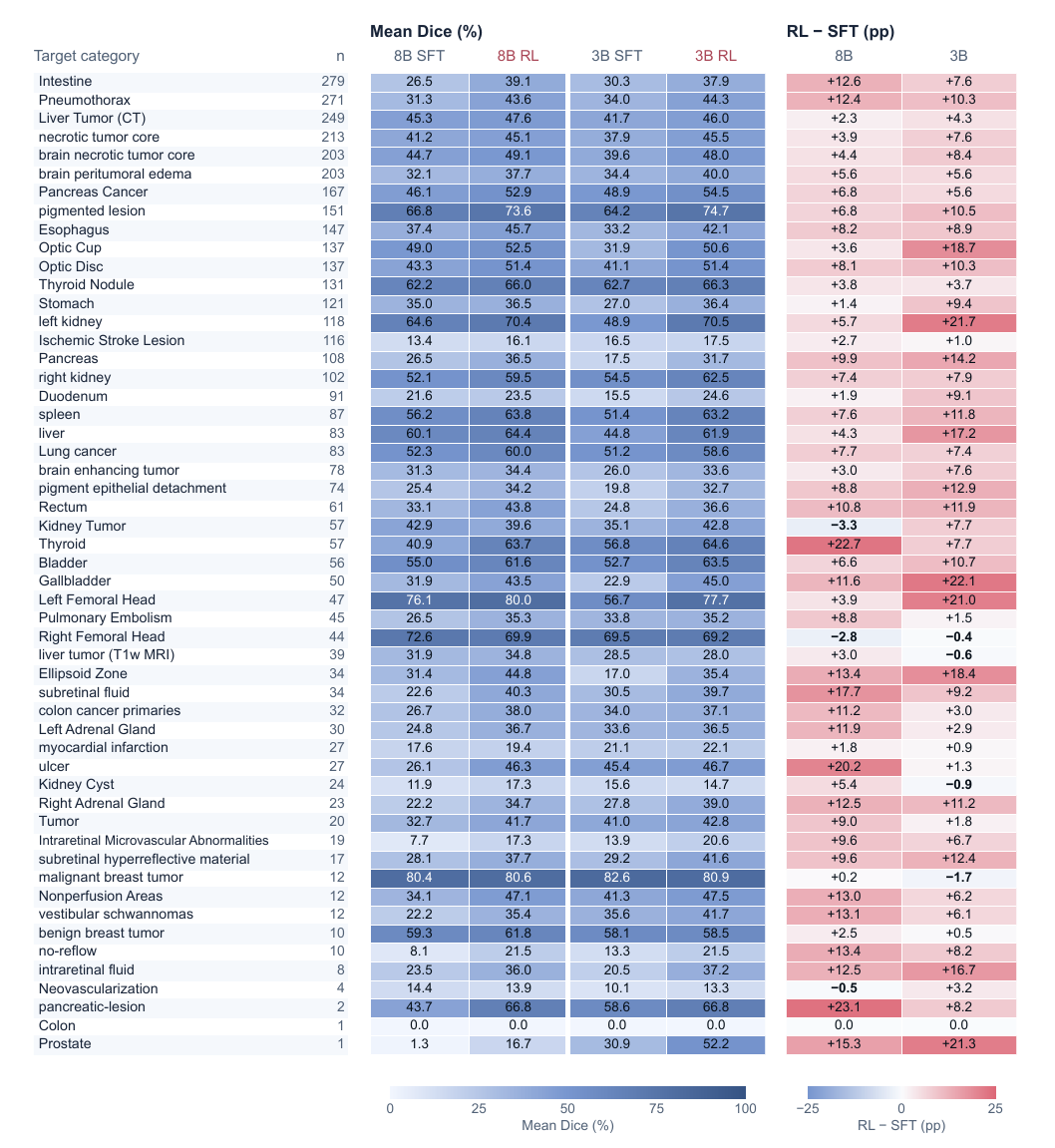}
    \caption{Mean Dice by segmentation target on the ComLesion++-24K test set. The four columns on the left report mean Dice (\%) for the SFT and RL checkpoints of each model size. The two columns on the right report the corresponding RL minus SFT differences in percentage points. Each row represents one target label, and \(n\) gives its number of test samples.}
    \label{fig:app-dice-by-target}
\end{figure*}

Figure~\ref{fig:app-dice-by-modality} shows that mean Dice increases after RL in all 13 modality or sequence groups for the 8B variant and in 12 of 13 groups for the 3B variant. CT accounts for 2,128 of the 4,164 test samples (51.1\%). Its gains of 6.67 pp for 8B and 9.29 pp for 3B contribute 3.41 and 4.75 pp, respectively, to the corresponding overall gains. Both variants also gain more than 10 pp on X-ray and optical coherence tomography (OCT).

The gain within a modality and its contribution to the overall score depend on different quantities. For example, visible-light photography has the largest gain for 8B (20.16 pp), with 27 test samples. For 3B, the largest modality-level gain is on scanning laser ophthalmoscopy (SLO), where mean Dice increases from 36.50\% to 51.00\%. T1-weighted MRI (\(n=39\)) is the only group with a decrease for 3B (\(-0.56\) pp), and the 8B variant gains 2.96 pp on the same samples.

\paragraph{Results by segmentation target.}
Figure~\ref{fig:app-dice-by-target} shows higher mean Dice after RL for 49 of the 53 target labels in the 8B variant and for 48 in the 3B variant. Both variants improve on 46 labels. For intestine, the most frequent target (\(n=279\)), Dice increases by 12.6 pp for 8B and 7.6 pp for 3B. For the left kidney (\(n=118\)), Dice increases by 5.7 pp for 8B and 21.7 pp for 3B, with both variants reaching about 70\% after RL. Dice decreases for both variants on the right femoral head (\(n=44\)), by 2.8 pp for 8B and 0.4 pp for 3B.

The target breakdown also shows how the gains within SLO are distributed. The 274 SLO samples are evenly split between optic cup and optic disc targets. For 3B, Dice increases by 18.7 pp for the optic cup and 10.3 pp for the optic disc, yielding the 14.50 pp gain for SLO reported in Fig.~\ref{fig:app-dice-by-modality}. For 8B, the corresponding gains are 3.6 and 8.1 pp. Thus, both targets improve for both model variants, with the larger SLO gain for 3B driven primarily by the improvement on the optic cup.

\section{Motivating Controlled Interventions on Spatial Reasoning}
\label{app:cot-spatial-grounding}

The Conclusion proposes controlled interventions to identify which aspects of generated language influence spatial predictions. As a first step, we examine whether the localization cues in the model's chain of thought (CoT) agree with the annotated target region and how that agreement relates to segmentation accuracy.

\paragraph{Evaluation protocol.}
We analyze the outputs generated by AFFIRM-Seg (8B) after RL on all 4,164 ComLesion++-24K test samples. For each sample, we give Qwen4-Max the original image, the segmentation query, the target label, a copy of the image with the ground-truth mask overlaid, and the generated text inside the \texttt{\textless think\textgreater} block. The reference overlay lets the judge check whether a stated spatial cue points to the annotated region. We collect the grades independently of the final answer, predicted mask, and Dice score, then pair each grade with the Dice score from the original segmentation evaluation. All grades are assigned automatically.

\paragraph{Spatial grounding rubric.}
Grade 0 indicates an explicit spatial claim that conflicts with the annotated target location. Grade 1 indicates that the CoT provides no usable image-specific localization cue. Grade 2 indicates a correct coarse location, and grade 3 indicates a specific, verifiable cue that correctly locates the target, such as a spatial relation to a visible landmark. When the available image evidence is insufficient to verify a claim needed for grading, the judge assigns an unverifiable label. The judge also returns a short quotation from the CoT and a brief justification.

\begin{figure}[t]
    \centering
    \includegraphics[width=\linewidth]{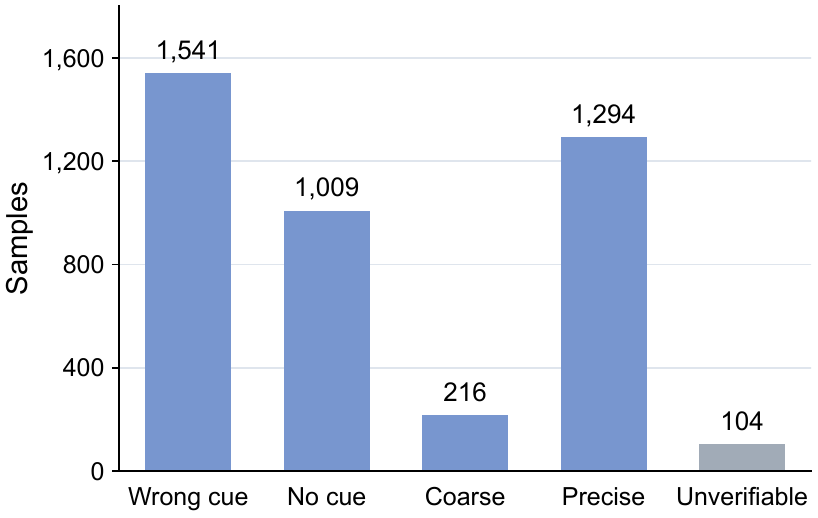}
    \caption{Distribution of Qwen4-Max spatial grounding grades for the generated CoTs on the ComLesion++-24K test set. The gray bar represents samples marked as unverifiable.}
    \label{fig:app-cot-grade-counts}
\end{figure}

\begin{figure}[t]
    \centering
    \includegraphics[width=\linewidth]{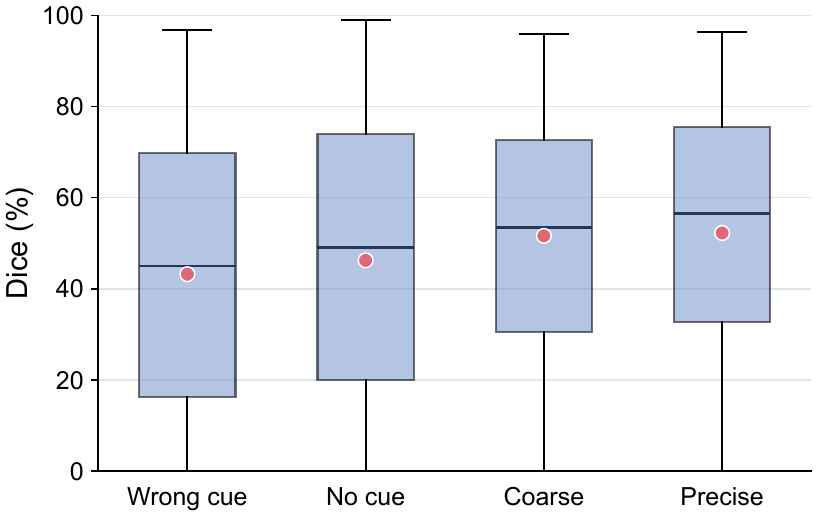}
    \caption{Per-sample Dice by spatial grounding grade. Each box spans the interquartile range. The horizontal line inside each box marks the median, and the pink dot marks the mean. The plot includes the 4,060 samples assigned an ordinal grade.}
    \label{fig:app-dice-by-cot-grade}
\end{figure}

\paragraph{Association with segmentation accuracy.}
Qwen4-Max assigns an ordinal grade to 4,060 samples and marks 104 as unverifiable (Fig.~\ref{fig:app-cot-grade-counts}). Mean Dice rises from 43.21\% for explicit localization errors to 46.23\% for CoTs without a usable localization cue, 51.62\% for correct coarse localization, and 52.25\% for specific and correct localization. The gap between the highest and lowest grades is 9.04 percentage points. The rank association across gradable samples is weak (Spearman's \(\rho=0.128\)), and the Dice distributions overlap substantially across grades (Fig.~\ref{fig:app-dice-by-cot-grade}). The test sample whose output lacked the segmentation token still contained a complete CoT and retains its original Dice of zero. Excluding the eight judgments flagged by the verbatim quotation check yields \(\rho=0.129\).

\paragraph{Implications for controlled interventions.}
The larger differences occur between CoTs with incorrect or missing localization cues and those with correct cues. Mean Dice differs by only 0.63 percentage points between correct coarse localization and specific correct localization. This pattern motivates testing the correctness of individual spatial relations. A paired intervention could change a single relation to an anatomical landmark and compare it with a meaning-preserving rewrite of the same phrase while keeping the image, query, and final answer text fixed. Measuring whether the predicted mask shifts in the direction specified by the edited relation would directly test whether the model uses that cue for localization.

\subsection{Qualitative Case Studies}
\label{app:qualitative-case-studies}

\begin{figure*}[p]
    \centering
    \includegraphics[width=\textwidth,height=0.84\textheight,keepaspectratio]{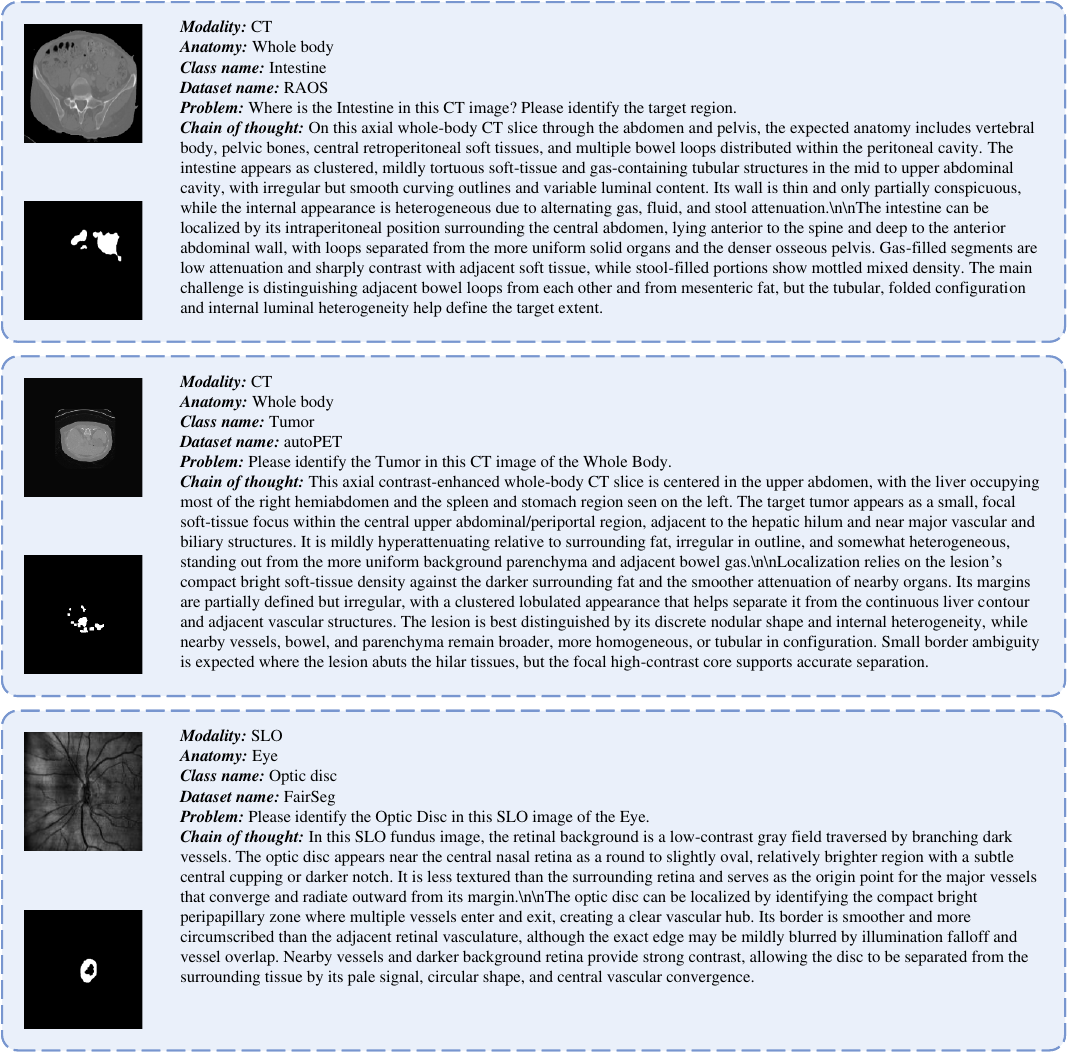}
    \caption{Example records from ComLesion++-24K. Each row shows the input image, the binary ground-truth mask, the sample metadata, the segmentation query, and the reference rationale. From top to bottom, the examples show the intestine (RAOS), a tumor (autoPET), and the optic disc (FairSeg).}
    \label{fig:app-dataset-case-study}
\end{figure*}

\paragraph{ComLesion++-24K dataset examples.}
Figure~\ref{fig:app-dataset-case-study} shows three examples from the datasets added to ComLesion++-24K. Each example pairs an image and its binary target mask with a segmentation query, a reference rationale, and metadata specifying the modality, anatomical region, target class, and source dataset. The examples cover intestine segmentation on a RAOS CT slice, tumor segmentation on a CT slice from autoPET, and optic disc segmentation in a FairSeg scanning laser ophthalmoscopy (SLO) image. The reference rationales describe different cues for localization and delineation, including the tubular appearance and luminal contents of bowel loops, the appearance of tumor tissue relative to nearby structures, and the convergence of retinal vessels near the optic disc.

\begin{figure*}[p]
    \centering
    \includegraphics[width=\textwidth,height=0.84\textheight,keepaspectratio]{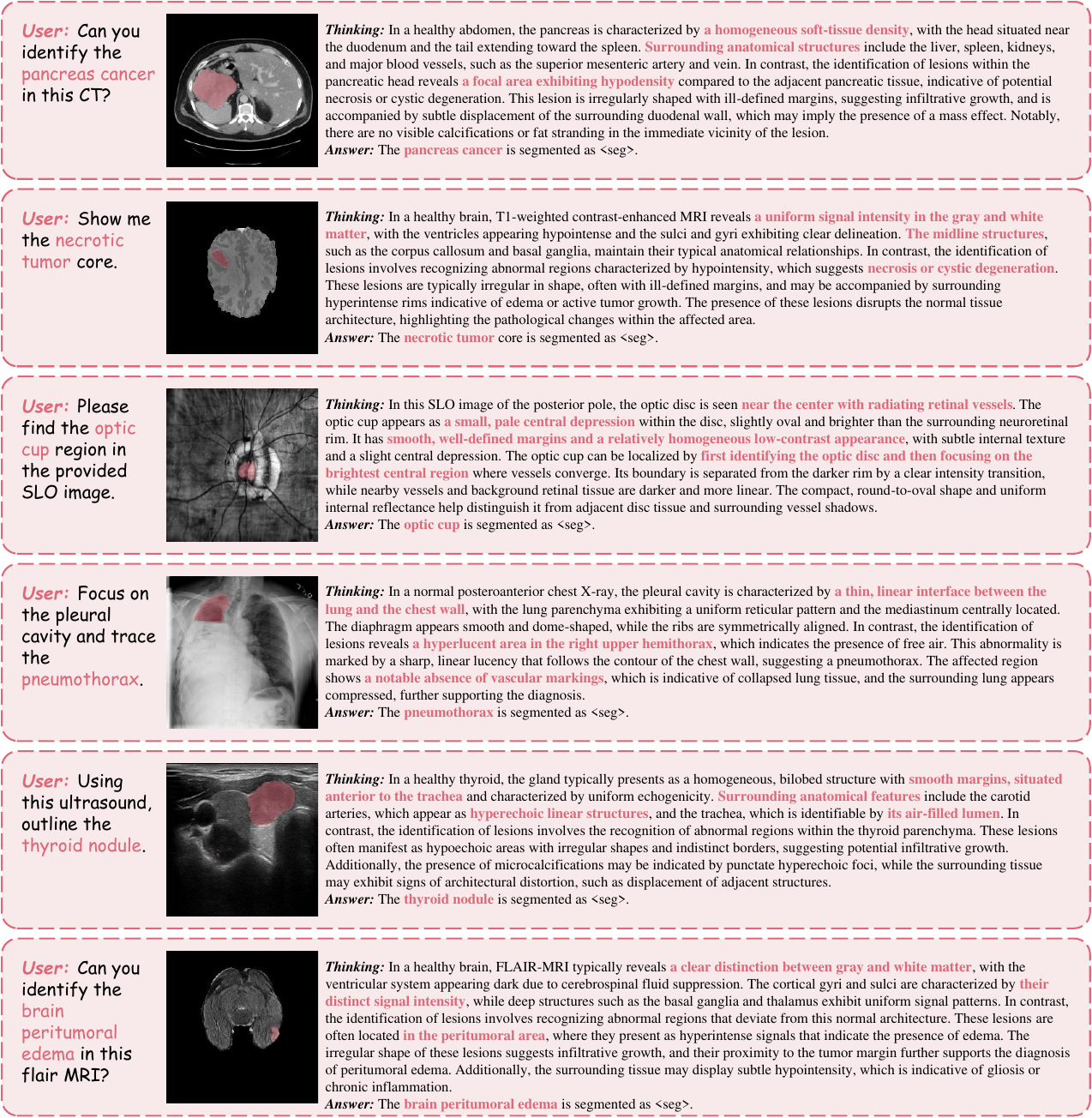}
    \caption{Selected qualitative results of AFFIRM-Seg (8B) after reinforcement learning on the ComLesion++-24K test set. Each row shows the user query, the predicted mask overlaid in pink on the input image, and the generated rationale and answer. Pink emphasis in the text highlights selected phrases for readability.}
    \label{fig:app-affirm-case-study}
\end{figure*}

\paragraph{AFFIRM-Seg outputs across imaging modalities.}
Figure~\ref{fig:app-affirm-case-study} presents six selected test cases with high mask overlap from AFFIRM-Seg (8B) after reinforcement learning. The cases cover pancreatic cancer in CT, the necrotic tumor core in contrast-enhanced T1-weighted MRI, the optic cup in SLO, pneumothorax in chest radiography, a thyroid nodule in ultrasound, and peritumoral edema in FLAIR MRI. Their Dice scores range from 88.98\% to 96.86\%. The generated rationale for the optic cup describes its position within the optic disc and refers to the surrounding neuroretinal rim. In the pneumothorax example, the rationale mentions increased lucency and the absence of vascular markings, and the predicted mask covers the apical region shown in the radiograph. The answer in each case names the requested target and includes the \texttt{\textless seg\textgreater} token.

